\documentclass[letterpaper]{article} 
\usepackage[preprint]{aaai2027}
\usepackage[hyphens]{url}  
\usepackage{graphicx} 
\usepackage{natbib}  
\usepackage{caption} 
\usepackage{amsmath}
\usepackage{amssymb}
\usepackage{booktabs}
\usepackage{multirow}
\usepackage{xcolor}
\usepackage{algorithm}
\usepackage{algorithmic}

\title{Pivot: Pathology Vision Ontology Text Alignment}
\author{
    Hanlin Long\textsuperscript{\rm 1},
    Zhao Chen\textsuperscript{\rm 1},
    Caleb Chen Cao\textsuperscript{\rm 2},
    Lei Chen\textsuperscript{\rm 1,\rm 2}\corresponding
}
\affiliations{
    \textsuperscript{\rm 1}The Hong Kong University of Science and Technology (Guangzhou), Guangzhou 511453, China\\
    \textsuperscript{\rm 2}The Hong Kong University of Science and Technology, Hong Kong, China\\
    hlong883@connect.hkust-gz.edu.cn, chenzhao@hkust-gz.edu.cn, caochen.hkust@gmail.com, leichen@cse.ust.hk
}

\begin{document}
\maketitle

\begin{abstract}
Pathology images contain richer ontological structure than captions typically express, creating a semantic gap in pathology vision-language (VL) pretraining.
We propose Pivot (Pathology Vision Ontology Text Alignment), which discovers image-relevant pathology ontologies and uses them as auxiliary alignment targets beyond the original image-caption pairs.
Pivot uses standardized ontology entries with curated narrations, applies ontology-wise Beta-CDF quantile normalization to similarities from multiple pretrained pathology VL encoders, and performs calibrated cross-encoder aggregation for assignment.
During pretraining, it preserves original image-caption pairs while adding retrieved narrations as separate text targets, avoiding caption rewriting or knowledge concatenation.
Image-Ontology Contrastive (IOC) learning aligns images with multiple narrations; Visual Ontology Consistency (VOC) regularizes non-self image pairs sharing ontologies.
Across matched Quilt-Net and KEP recipes, Pivot improves average weighted F1 by 0.09--0.11 and balanced accuracy by 0.09--0.10 on three zero-shot tasks.
Scaled to 2.9M public pairs, Pivot-H records the highest average point estimates among the compared models on nine patch-level zero-shot tasks, with 0.73 weighted F1 and 0.76 balanced accuracy.
With 223,169 public pairs, PivotP reaches 0.67 on both metrics, matching or exceeding models trained on over five times more data.
\end{abstract}

\begin{links}
    \link{Code and Extended Version}{https://pivotpathology.github.io}
\end{links}

\section{Introduction}
\label{sec:intro}

\begin{figure}[t]
  \centering
  \includegraphics[width=0.85\linewidth]{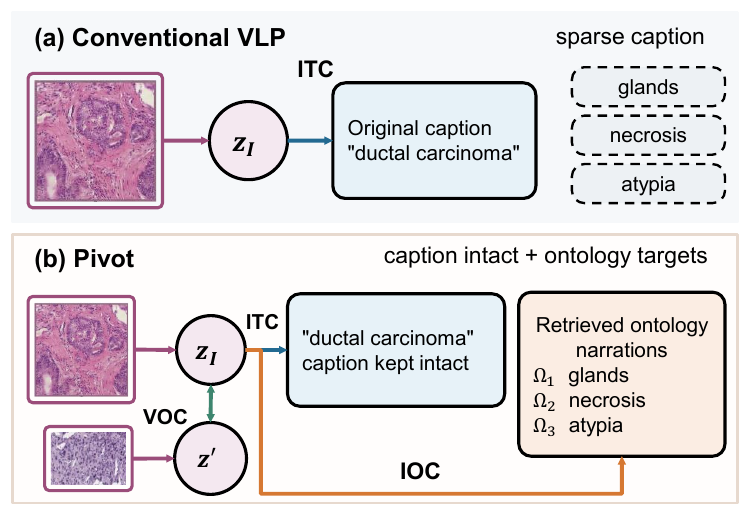}
  \caption{
    Motivation for Pivot. (a) Conventional VLP aligns each image only with its sparse caption, leaving visible pathology concepts unsupervised. (b) Pivot preserves the original image-caption pair, uses IOC to align the image with retrieved ontology narrations, and uses VOC to treat distinct images sharing ontologies as visual positives.
  }
  \label{fig:context}
\end{figure}

\begin{figure*}[t]
  \centering
  \includegraphics[width=0.9\textwidth]{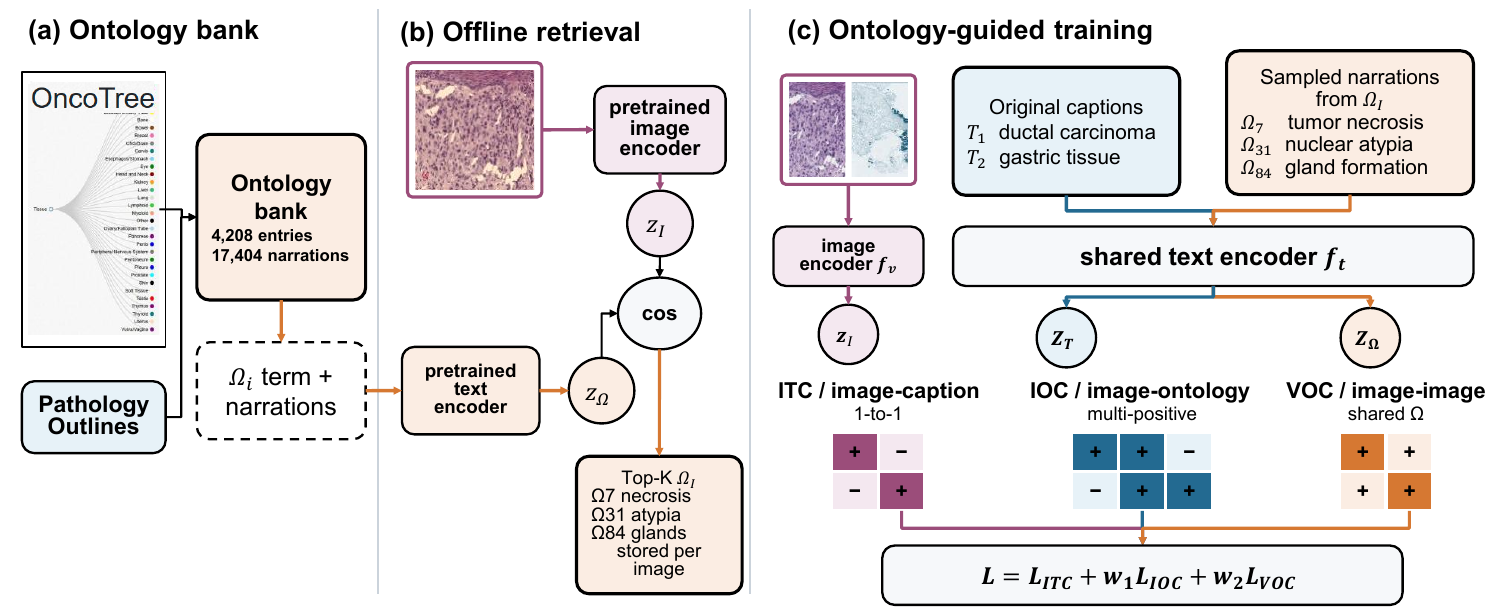}
  \caption{
  Overview of Pivot. (a) The ontology bank contains 4,208 OncoTree entries~\cite{kundra_oncotree_2021} and 17,404 curated narrations collected using the ontology construction procedure of \citet{zhou_knowledge-enhanced_2024}. (b) Offline retrieval converts image-ontology similarity scores from pretrained pathology VL encoders into ontology-wise quantiles, aggregates the quantiles across encoders, and stores each image's top-$K$ ontologies. (c) Training resamples narrations each epoch: ITC retains the original image-caption pairs, IOC aligns images with ontology narrations, and VOC aligns non-self images sharing ontologies.
  }
  \label{fig:context-loss}
\end{figure*}

Contrastive Language-Image Pretraining (CLIP)~\cite{pmlr-v139-radford21a} learns visual representations by aligning paired images and text.
CLIP-style pretraining has been effective in general-domain ImageNet studies~\cite{deng_imagenet_2009,ge_improving_2023, novack_chils_2023}, artworks~\cite{conde_clip-art_2021}, remote sensing~\cite{li_rs-clip_2023}, and histopathology~\cite{Lu_2023_CVPR,huang_visuallanguage_2023,ikezogwo_quilt-1m_2023,javed_cplip_2024,lu_visual-language_2024,Maleki2024A,Han2025mscpt}.
The standard CLIP target treats the paired caption as an image's sole positive text and every off-diagonal image-text pairing in the batch as negative.
This one-pair target is incomplete in pathology because a caption rarely accounts for everything visible in a patch.
Cellular morphology, tissue architecture, and disease-specific patterns may coexist, while the caption records only a diagnosis or brief observation.
Visible pathology concepts omitted from the caption receive no text target.
Two patches that share an omitted concept also receive no positive relation from ITC, while their off-diagonal image-caption pairings remain negative.
Figure~\ref{fig:context} shows these missing cross-modal and image-image supervision paths.

Several methods add textual supervision to paired image-caption data.
BLIP~\cite{li_blip_2022} generates captions, K-LITE~\cite{shen_k-lite_2022} retrieves external knowledge, NLIP~\cite{huang_nlip_2023} trains with generated caption augmentations, and PC$^2$~\cite{duan_pc2_2024} substitutes concepts within a batch.
Generated pathology captions are expensive and can hallucinate or misuse specialized terms.
Appending long ontology definitions can exceed the typical 77-token context, while replacing captions removes lesion location, tissue context, and other metadata.
Region-aware medical VL models such as AOR~\cite{li2025aor} and ECAMP~\cite{WANG2025ECAMP} use anatomical regions or bounding boxes, but region and box annotations are often unavailable or ill-defined for diffuse tissue patterns.
We therefore seek concept-level supervision that preserves the image-caption corpus and the dual-encoder architecture and does not require spatial annotation.

We introduce \textbf{Pivot} (Pathology Vision Ontology Text Alignment), which assigns ontology narrations to individual images and uses the assigned narrations as auxiliary text targets (Figures~\ref{fig:context} and~\ref{fig:context-loss}).
Pivot has an offline retrieval stage and an ontology-guided training stage.
For retrieval, multiple pathology VL encoders score each image-ontology pair.
Pivot converts the raw image-ontology similarity scores to ontology-wise quantiles, aggregates the resulting quantiles across encoders, and selects the top-$K$ entries for each image.
During training, the original image-caption pairs remain intact, and one narration per retrieved ontology is resampled each epoch.
Each narration is a separate text occurrence and remains subject to the text encoder's context limit.

During pretraining, Pivot retains standard image-text contrastive learning (ITC) for the original captions and adds two ontology-guided objectives.
Image-Ontology Contrastive (IOC) learning aligns each image with its retrieved narrations, supplying text targets for concepts omitted from the caption.
Visual Ontology Consistency (VOC) encourages consistent representations across non-self images that share retrieved ontologies.
IOC and VOC change the training supervision rather than the model architecture, although encoding the additional narrations adds measured training overhead.
KEP distills from a knowledge encoder~\cite{zhou_knowledge-enhanced_2024}, PC$^2$ refines captions~\cite{duan_pc2_2024}, PhenoLIP distills a phenotype-graph space~\cite{liang_phenolip_2026}, and KEEP reorganizes pathology pairs using a hierarchical disease graph~\cite{zhou_keep_2026}.
Pivot instead uses image-wise ontology retrieval and in-batch narrations while preserving the original image-caption corpus and dual-encoder design.

Experiments first compare matched training recipes and then examine model scaling and data efficiency.
Under matched Quilt-Net and KEP recipes, Pivot improves average zero-shot weighted F1 by 0.09--0.11 and balanced accuracy by 0.09--0.10 across three tasks.
With 2.9M public pairs, Pivot-H obtains the highest average point estimates among the compared models on nine patch-level zero-shot tasks, reaching 0.73 weighted F1 and 0.76 balanced accuracy.
PivotP tests data efficiency: with 223,169 public pairs, PivotP reaches 0.67 weighted F1 and 0.67 balanced accuracy and matches or exceeds models in the comparison trained with over five times as many pairs.

Our contributions are as follows:
\begin{itemize}
\item \textit{Calibrated cross-encoder ontology retrieval.} Ontology-wise quantiles make scores from multiple pathology VL encoders comparable when retrieving from a 4,208-entry bank.
\item \textit{Ontology-in-batch training.} Sampled narrations provide additional text targets without rewriting the original captions or adding model components.
\item \textit{New contrastive targets.} IOC aligns images with retrieved narrations, while VOC links non-self images that share ontologies.
\item \textit{Controlled and scaled evaluation.} Pivot improves two matched training recipes; Pivot-H and PivotP show strong average performance at different data scales.
\end{itemize}

\section{Related Work}
\paragraph{Contrastive image-language pretraining and data refinement.}
CLIP \cite{pmlr-v139-radford21a} and stronger general-domain variants \cite{Cherti_2023_CVPR,Fang_2023_CVPR,li2023clipa,xu2024demystifying,ma_mode_2024} learn transferable image-text alignment from paired instances.
NLIP \cite{huang_nlip_2023} completes noisy captions with generated text, PC$^2$ \cite{duan_pc2_2024} uses pseudo-classification and pseudo-captioning for noisy correspondence, and Sieve \cite{DBLP:conf/cvpr/0002EAYALM24} prunes multimodal data with captioning models.
These methods improve the quality or selection of paired data but do not explicitly expose fine-grained pathology ontology semantics.

\paragraph{Medical and pathology representation learning.}
Pathology VLP has extended contrastive pretraining to WSI and patch analysis \cite{Lu_2023_CVPR,Maleki2024A} through PLIP \cite{huang_visuallanguage_2023}, Quilt \cite{ikezogwo_quilt-1m_2023,Seyfioglu_2024_CVPR}, CONCH \cite{lu_visual-language_2024}, PathGen-CLIP \cite{sun_pathgen-16m_2024}, MUSK \cite{xiang_visionlanguage_2025}, and MR-PLIP \cite{albastaki2025mrplip}.
MR-PLIP relies on LLM-generated multi-resolution WSI pairs and has no evaluation-ready official checkpoint, so it is not a controlled baseline for our fixed-data experiments.
Related medical models encode task-specific clinical priors for CT \cite{cui_collaborative_2020} or, as in MAVL \cite{phan2024mavl}, use aspect prompts and an additional Transformer for chest radiographs; these tasks and architectures differ from histopathology patch-level dual encoders.
Pivot preserves the original pathology image-caption pairs and adds image-dependent ontology narrations without changing the dual-encoder architecture.

\paragraph{Knowledge-assisted vision-language pretraining.}
K-LITE \cite{shen_k-lite_2022} retrieves external concept knowledge, and KEP \cite{zhou_knowledge-enhanced_2024} distills pathology ontology knowledge through a dedicated encoder.
PhenoLIP \cite{liang_phenolip_2026} distills a phenotype-graph space, while KEEP \cite{zhou_keep_2026} reorganizes pathology pairs using a hierarchical disease graph.
These methods alter the knowledge teacher, model components, corpus organization, or training stages and therefore are not matched drop-in baselines for the fixed Quilt-Net and KEP recipes.
Pivot instead retrieves image-wise ontology narrations for an unchanged paired corpus and adds cross- and intra-modal contrastive targets to the standard dual encoder.

\section{Problem Formulation}

\noindent\textit{Definition 1 (pathology ontology entry).}
We use \emph{ontology} for a pathology entity $\Omega_i$ paired with curated descriptions that distinguish it from other entities; $\phi(\Omega_i)$ denotes one such narration.

\noindent\textit{Definition 2 (patch-level image-ontology alignment).}
Given an image-text dataset $\mathcal{D}=\{(I_u,T_u)\}$, let $\Omega_{I_u}$ denote the set of visual ontologies present in image $I_u$.
Let $f_v$ and $f_t$ be image and text encoders, $s^\Omega_{u,i}=f_v(I_u)^\top f_t(\phi(\Omega_i))$, and $s^T_{u,v}=f_v(I_u)^\top f_t(T_v)$.
Patch-level image-ontology alignment maximizes similarity to ontologies present in an image and minimizes similarity to absent ontologies:
\begin{align}
\max_{f_v,f_t}\quad & {\textstyle\sum_u\sum_{\Omega_i\in\Omega_{I_u}}}s^\Omega_{u,i}, \nonumber\\
\min_{f_v,f_t}\quad & {\textstyle\sum_u\sum_{\Omega_j\notin\Omega_{I_u}}}s^\Omega_{u,j}.
\label{eq:concept_abstract}
\end{align}
The maximization target aligns an image with its constituent ontologies; the minimization target separates unrelated ontologies.

Standard VLP applies the same two directions to image-caption pairs:
\begin{align}
\max_{f_v,f_t}\quad & {\textstyle\sum_u}s^T_{u,u}, \nonumber\\
\min_{f_v,f_t}\quad & {\textstyle\sum_u\sum_{v\neq u}}s^T_{u,v}.
\label{eq:vlp_abstract}
\end{align}
Because standard VLP uses captions rather than ontology narrations, it directly supervises an ontology only when the paired caption $T_u$ expresses that ontology.
Concise pathology captions and text-encoder context limits therefore leave many visual concepts without textual supervision.

Pivot retains the image-caption objective and adds retrieved ontology narrations as auxiliary targets.
At the problem level, Pivot combines the caption and ontology targets in both optimization directions:
\begin{align}
\max_{f_v,f_t}\quad & {\textstyle\sum_u}s^T_{u,u}
+{\textstyle\sum_u\sum_{\Omega_i\in\Omega_{I_u}}}s^\Omega_{u,i}, \nonumber\\
\min_{f_v,f_t}\quad & {\textstyle\sum_u\sum_{v\neq u}}s^T_{u,v}
+{\textstyle\sum_u\sum_{\Omega_j\notin\Omega_{I_u}}}s^\Omega_{u,j}.
\label{eq:context_abstract}
\end{align}
ITC and IOC instantiate the image--caption and image--ontology terms of Equation~\eqref{eq:context_abstract}, respectively.
VOC adds a separate image--image objective defined in Equations~\eqref{eq:vcc_pos_neg} and~\eqref{eq:pos_neg_vcc_loss} and combined with ITC and IOC in Equation~\eqref{eq:context_loss}.
This patch-level formulation applies to tiles at their observed magnifications and requires neither region boundaries nor WSI-level concept localization.

\section{Methodology}

The Pivot framework consists of two stages.
First, ensembled similarity-based ontology detection retrieves the top-$K$ pathology ontologies for each image using calibrated cross-encoder aggregation.
Second, ontology-in-batch training injects sampled ontology narrations into the text batch and optimizes image-caption alignment together with ontology-guided contrastive objectives.

\begin{figure}[t]
  \centering
  \includegraphics[width=\linewidth]{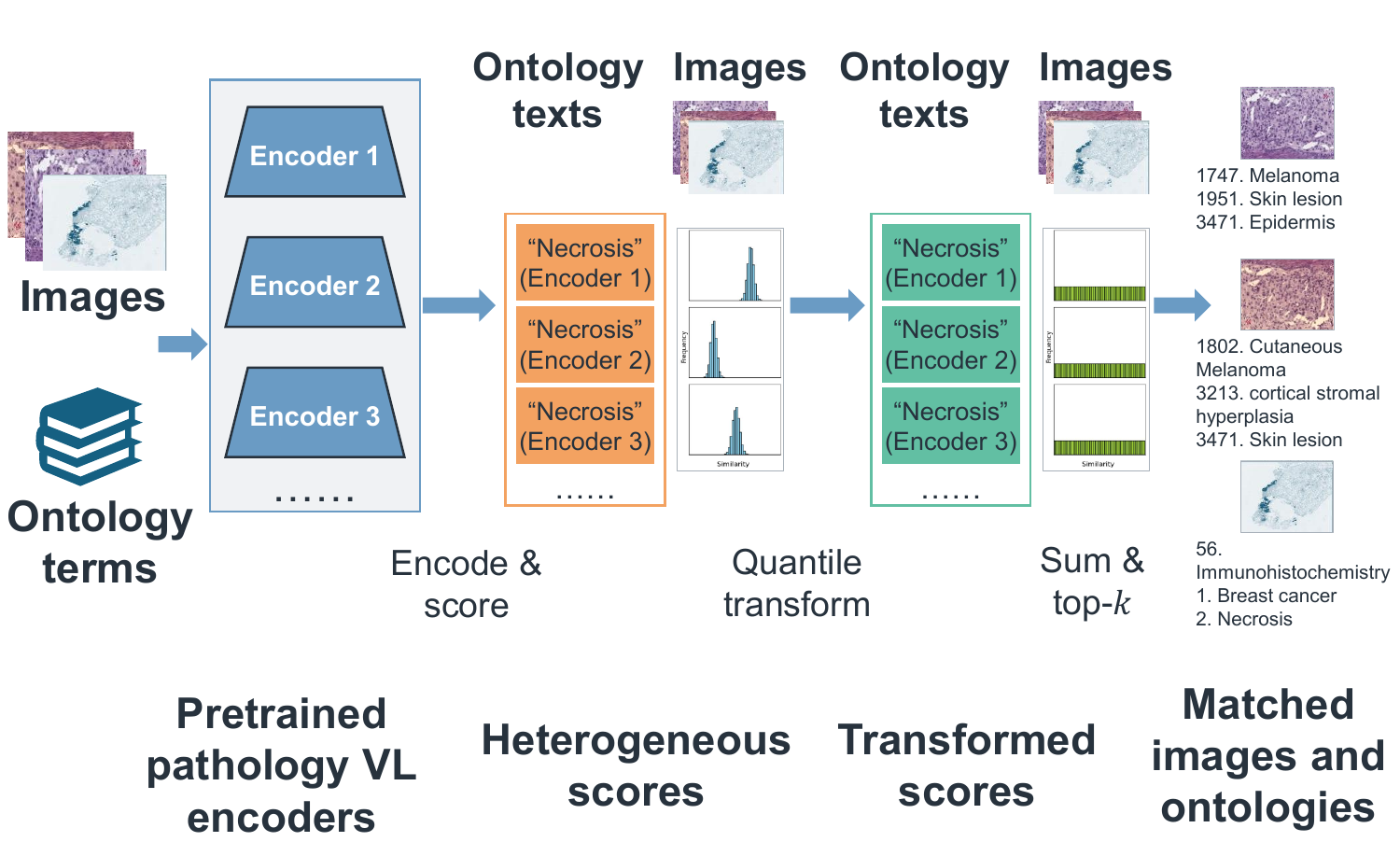}
  \caption{Ensembled similarity-based ontology detection through calibrated cross-encoder aggregation. Multiple pretrained pathology VL encoders independently score each image-ontology pair. Pivot converts each encoder-ontology score distribution into quantiles, sums the comparable scores, and assigns the top-$K$ ontologies to each image.}
  \label{fig:ensemble-retrieval}
\end{figure}

\subsection{Ensembled Similarity-Based Ontology Detection}
\label{sec:concepts}

\paragraph{Ontology library.}
As illustrated in Figure~\ref{fig:context-loss}(a), each ontology entry $\Omega_i$ is associated with 2 to 10 narration texts, denoted as $\{T_{\Omega_i,j}\}_{j=1}^{n_i}$.
These narrations provide textual descriptions of pathology entities rather than visual exemplars.
We use these curated ontology texts without task-specific annotation in our study.

\paragraph{Image-ontology similarity.}
Let $\mathcal{M}$ denote a set of pretrained pathology VL encoders.
For encoder $m \in \mathcal{M}$, we use its image branch $g_v^m$ to encode an image $I_u$ and its text branch $g_t^m$ to encode ontology narrations:
\begin{equation}
z_{u}^{m}=g_v^m(I_u), \quad
z_{\Omega_i,j}^{m}=g_t^m(T_{\Omega_i,j}).
\end{equation}
The raw similarity between image $I_u$ and ontology $\Omega_i$ under encoder $m$ is defined as the maximum cosine similarity over all narrations of that ontology:
\begin{equation}
 c_m(I_u,\Omega_i)=\max_j \cos\left(z_u^m,z_{\Omega_i,j}^m\right).
\end{equation}
Because a Beta distribution is supported on $[0,1]$, we map the cosine score from $[-1,1]$ to that interval before calibration:
\begin{equation}
s_m(I_u,\Omega_i)=\frac{c_m(I_u,\Omega_i)+1}{2}.
\end{equation}

\paragraph{Calibrated cross-encoder aggregation.}
Figure~\ref{fig:ensemble-retrieval} summarizes how Pivot combines multiple retrieval encoders to obtain image-wise ontology assignments.
Different pretrained encoders produce heterogeneous embedding spaces, so raw similarity scores cannot be summed directly.
We normalize the score distribution for each encoder-ontology pair before aggregation.
For each pair $(m,\Omega_i)$, let $S_{m,i}=\{s_m(I_u,\Omega_i)\}_u$ be the normalized similarity scores over all pretraining images.
We fit a Beta distribution to $S_{m,i}$ using the method of moments:
\begin{align}
\alpha_{m,i} &= \bar{s}\left(\frac{\bar{s}(1-\bar{s})}{\sigma^2}-1\right), \nonumber \\
\beta_{m,i} &= (1-\bar{s})\left(\frac{\bar{s}(1-\bar{s})}{\sigma^2}-1\right),
\end{align}
where $\bar{s}$ and $\sigma^2$ are the sample mean and variance of $S_{m,i}$.
The Beta CDF is a lightweight default for this bounded-score setting. After cosine scores are mapped to $[0,1]$, a two-parameter Beta family can represent symmetric or skewed distributions with different concentrations and boundary behavior, matching the prior that encoder-ontology pairs differ mainly in score location and concentration on a common bounded support. It requires no learned calibration model, and we do not assume that it is the uniquely valid CDF.
We compute the moments in double precision and use the Beta fit only when it yields finite positive parameters and satisfies $0<\sigma^2<\bar{s}(1-\bar{s})$.
Degenerate or invalid fits fall back to a tie-aware empirical CDF, which preserves within-pair ranks without introducing another tunable hyperparameter (Appendix Section~\ref{sec:supp_impl}, Equation~\eqref{eq:supp_midrank}).
Each score is then transformed by the corresponding cumulative distribution function:
\begin{equation}
s'_m(I_u,\Omega_i)=F_{\alpha_{m,i},\beta_{m,i}}\left(s_m(I_u,\Omega_i)\right).
\end{equation}
This mapping represents each score by its quantile within an encoder-ontology pair and preserves rank order within that pair; the transformed values are normalized scores rather than calibrated relevance probabilities.
Other pairwise estimated monotone CDFs or rank-normalization rules can be substituted within the same aggregation framework, provided that they preserve within-pair ordering and place heterogeneous encoders on a comparable quantile scale.
The final aggregated score is
\begin{equation}
S^*(I_u,\Omega_i)=\sum_{m\in\mathcal{M}} s'_m(I_u,\Omega_i).
\end{equation}
For each image, we select the top-$K$ ontologies according to $S^*$:
\begin{equation}
\hat{\Omega}_{I_u}=\operatorname{TopK}_{\Omega_i} S^*(I_u,\Omega_i).
\end{equation}

\subsection{Ontology-in-Batch Augmentation}

\begin{figure}[t]
  \centering
  \includegraphics[width=\linewidth]{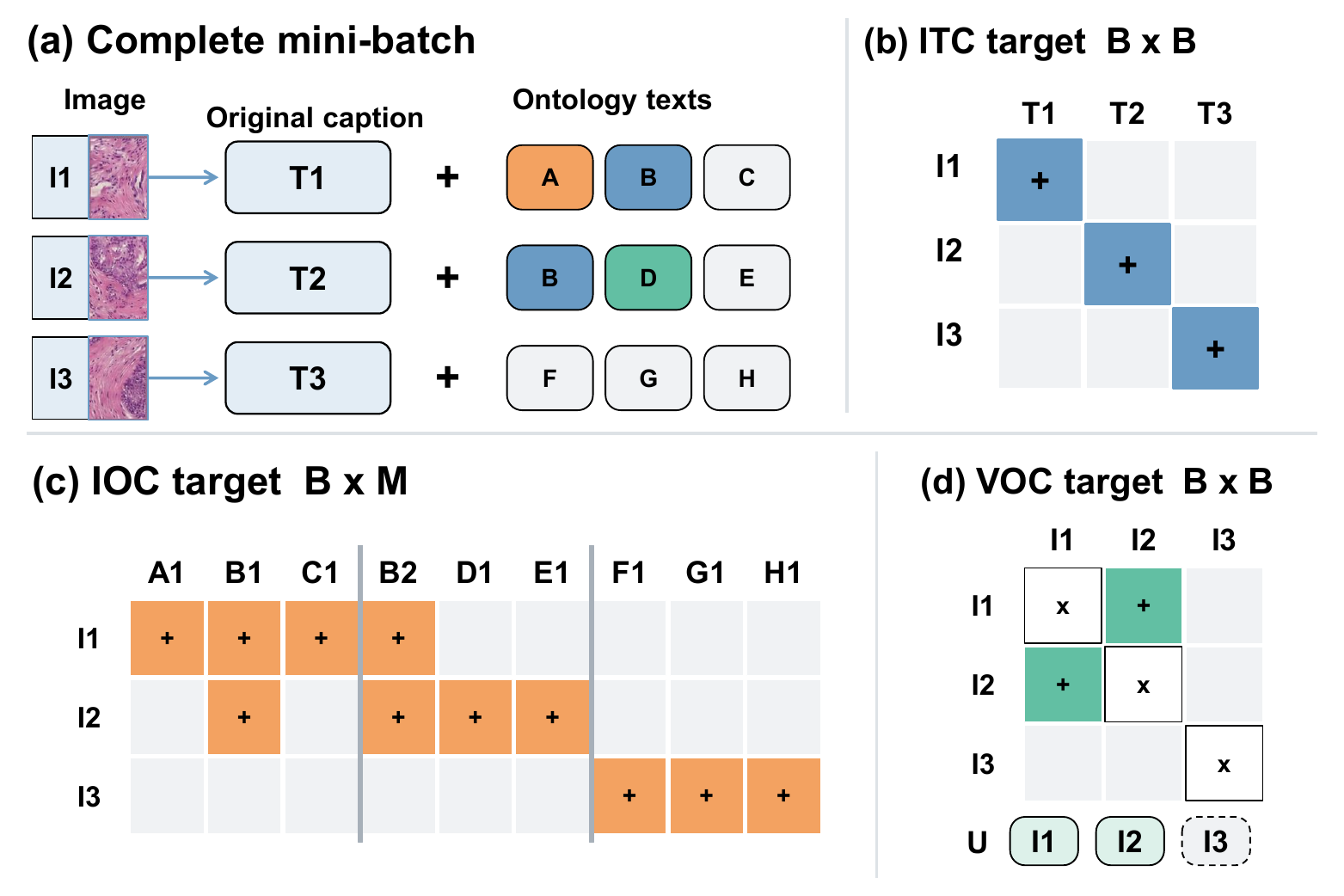}
  \caption{Batch composition and contrastive targets. (a) Each image has one caption and three sampled narrations. (b) ITC pairs images with their captions. (c) IOC matches images to texts. I1 and I2 both match B1 and B2 because both retrieve B. (d) VOC links I1 and I2 directly. Crosses exclude self-pairs. Only I1 and I2 belong to the set of active anchors $U$.}
  \label{fig:ioc-voc-targets}
\end{figure}

During training, each sampled image-caption pair $(I_u,T_u)$ is augmented with narrations from its retrieved ontology set $\hat{\Omega}_{I_u}$.
At every epoch, we independently resample one narration $T_{\Omega_i,j}$ for every $\Omega_i \in \hat{\Omega}_{I_u}$ and append it to the text-side batch.
For a mini-batch of $B$ images and a fixed retrieval count $K$, this produces $M=BK$ ontology narration occurrences.
Repeated ontology entries and identical narration texts are retained as separate occurrences rather than deduplicated.
The original caption $T_u$ remains unchanged.
This design distributes ontology knowledge across $K$ separate text targets instead of concatenating it into one caption, thereby bypassing a single sequence's context budget. Each narration still follows the underlying text encoder's context limit, while the original caption and its non-ontological metadata, such as tissue site, lesion location, and specimen context, remain intact.
Figure~\ref{fig:ioc-voc-targets} shows the complete augmented batch and the target masks used by all three contrastive objectives.

\subsection{Pivot Contrastive Objectives}
\label{sec:losses}

\paragraph{Shared contrastive loss.}
The three objectives differ in what each anchor can match and which matches count as positives.
Let $X=(x_i)$ and $Y=(y_j)$ be sequences of normalized embeddings from the trainable image and text encoders $f_v$ and $f_t$.
For anchor $i$, let $D_i$ contain the candidate indices and let the binary mask $P_{ij}$ identify positives among them.
Write $d_i=\sum_{j\in D_i}P_{ij}$ and $U=\{i:d_i>0\}$.
With the standard learnable CLIP temperature $\tau$, define
\begin{equation}
\label{eq:shared_loss}
\begin{gathered}
s_{ij} = x_i^\top y_j/\tau, \qquad
p_{ij} = \frac{\exp(s_{ij})}{\sum_{k\in D_i}\exp(s_{ik})},\\
\mathcal{C}(X,Y;P) =
-\frac{1}{|U|}\sum_{i\in U}\sum_{j\in D_i}
\frac{P_{ij}}{d_i}\log p_{ij}.
\end{gathered}
\end{equation}
The target distributes unit mass equally among the positives of each anchor.
The softmax includes every candidate in $D_i$.
An empty $U$ gives zero loss.
For image--text alignment, all entries on the opposite side are candidates.
Reversing the direction transposes the mask, so each original column becomes a row with its own normalization.

\paragraph{Image--text contrastive learning (ITC).}
Let $V=(f_v(I_u))_{u=1}^{B}$ and $E=(f_t(T_v))_{v=1}^{B}$ denote the image and caption embeddings.
The mask $P^T_{uv}=\mathbf{1}[u=v]$ pairs each image with its original caption.
Each row and column has one positive (Figure~\ref{fig:ioc-voc-targets}(b)). The two directions normalize over all $B$ captions for each image and all $B$ images for each caption, respectively.
\begin{equation}
\label{eq:clip_loss}
\mathcal{L}_{\mathrm{ITC}} =
\tfrac12\bigl[\mathcal{C}(V,E;P^T)
+\mathcal{C}(E,V;(P^T)^\top)\bigr].
\end{equation}

\paragraph{Image--ontology contrastive learning (IOC).}
Let $A_a$ be the $a$th sampled narration, $\omega(A_a)$ its ontology ID, and $O=(f_t(A_a))_{a=1}^{M}$.
The $B\times M$ mask matches each image to every narration occurrence whose ID belongs to its retrieved set:
\begin{equation}
\label{eq:ioc_mask}
P^O_{ua}=\mathbf{1}\bigl[\omega(A_a)\in\hat{\Omega}_{I_u}\bigr].
\end{equation}
For each image, we normalize the target row over matching narration occurrences and the softmax over all $M$ occurrences. For each narration, we normalize the target column over matching images and the softmax over all $B$ images.
In Figure~\ref{fig:ioc-voc-targets}(c), I1 matches A1, B1, C1 and B2, each with weight $1/4$. In the reverse direction, B1 matches I1 and I2, each with weight $1/2$.
\begin{equation}
\label{eq:final_ic_loss}
\mathcal{L}_{\mathrm{IOC}} =
\tfrac12\bigl[\mathcal{C}(V,O;P^O)
+\mathcal{C}(O,V;(P^O)^\top)\bigr].
\end{equation}

\paragraph{Visual ontology consistency (VOC).}
Both sides now contain images. For each anchor $u$, exclude the image itself from the target and the softmax denominator:
\begin{equation}
\label{eq:vcc_pos_neg}
\begin{aligned}
D_u &= \{v\in\{1,\ldots,B\}:v\ne u\},\\
P^V_{uv} &= \mathbf{1}\bigl[v\in D_u,\,
\hat{\Omega}_{I_u}\cap\hat{\Omega}_{I_v}\ne\varnothing\bigr].
\end{aligned}
\end{equation}
Both image orders are included, so we apply Equation~\eqref{eq:shared_loss} once, with each image that has a positive neighbor serving as an anchor:
\begin{equation}
\label{eq:pos_neg_vcc_loss}
\mathcal{L}_{\mathrm{VOC}}=\mathcal{C}(V,V;P^V).
\end{equation}
For a given anchor, VOC weights all positive neighbors equally, regardless of the number of shared IDs.
In Figure~\ref{fig:ioc-voc-targets}(d), I1 and I2 share B and form one positive pair. I3 has no positive neighbor and remains a candidate for the other anchors.
If I1 and I2 shared another ID, their VOC mask entry would still be one. In IOC, the additional ID would give them more common text targets beyond B1 and B2.

\begin{figure*}[t]
  \centering
  \includegraphics[width=0.98\textwidth]{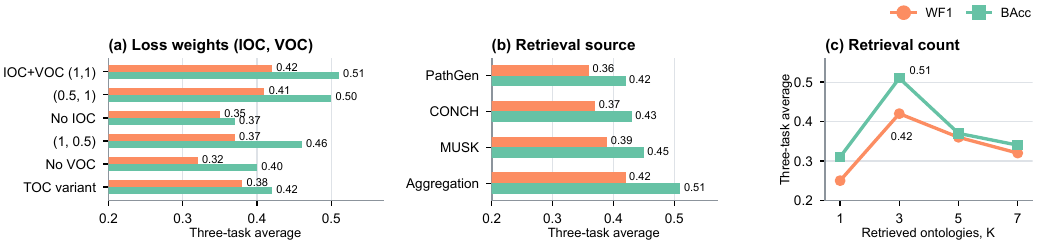}
  \caption{Development-scale ablations on Pivot-Quilt. Each panel plots the three-task average WF1 and BAcc for (a) loss weights in $(\mathrm{IOC},\mathrm{VOC})$ order, (b) individual retrieval encoders vs. calibrated cross-encoder aggregation, and (c) the retrieval count $K$.
  }
  \label{fig:ablation-summary}
\end{figure*}

\paragraph{The Pivot loss.}
We combine the two image--text objectives with the visual consistency term:
\begin{equation}
\label{eq:context_loss}
\mathcal{L}_{\mathrm{Pivot}}=
\mathcal{L}_{\mathrm{ITC}}+w_1\mathcal{L}_{\mathrm{IOC}}+w_2\mathcal{L}_{\mathrm{VOC}}.
\end{equation}
The weights $w_1$ and $w_2$ control ontology grounding and visual consistency, respectively. All three objectives use the same dual encoder.

\section{Main Results}

\subsection{Experiments}
\label{section:abl}
\paragraph{Controlled recipes.}
We integrate Pivot into Quilt-Net~\cite{ikezogwo_quilt-1m_2023} and KEP~\cite{zhou_knowledge-enhanced_2024}, matching each baseline's data, encoders, initialization, learning rates, and 15-epoch duration.
Pivot-Quilt uses OpenAI CLIP/ViT-B-32 initialization~\cite{pmlr-v139-radford21a} and global batch size 4,096; Pivot-KEP uses the KEP CLIP/ViT-B-32 and BioMedBert encoders~\cite{pubmedbert} with batch size 256.
Both use Adam and a constant learning-rate schedule.
We select the shared Pivot default once from the Pivot-Quilt development ablations: unit weights $w_1=w_2=1$ give the highest joint average among the tested loss settings, and $K=3$ gives the highest average among the tested retrieval counts.
These values are then frozen for every other recipe and model scale rather than tuned per downstream task.
Ontology retrieval applies calibrated cross-encoder aggregation to PathGen-CLIP, CONCH, and MUSK scores.
Images receive only resize and center crop, texts are truncated after 77 tokens, and embeddings are $L_2$-normalized. Appendix Section~\ref{sec:supp_impl} describes infrastructure and data hygiene.

\paragraph{Dataset and evaluation.}
Pivot-Quilt and Pivot-KEP use Quilt-1M~\cite{ikezogwo_quilt-1m_2023} and are evaluated on the CONCH patch-level suite~\cite{lu_visual-language_2024}: CRC-100K~\cite{kather_jakob_nikolas_2018_1214456,kather_predicting_2019}, SICAP~\cite{SILVARODRIGUEZ2020105637}, and WSSS4LUAD~\cite{han2022wsss4luadgrandchallengeweaklysupervised,Han2022Multilayer}.
These tasks constitute the development suite; we report WF1 and BAcc using CONCH-style prompt ensembling, with complete prompts in the accompanying code.
Retrieval processes pretraining images only, and an MD5 audit against every downstream ROI image found no exact overlap.

\paragraph{Results.}
Table~\ref{tab:ab1} shows higher average point estimates under both matched recipes; these comparisons, rather than the heterogeneous scaled-model table, isolate the effect of adding Pivot.

\begin{table}[t]
  \centering
  \setlength{\tabcolsep}{1mm}
  {\small
  \begin{tabular}{@{}lcccc@{}}
    \toprule
Model & CRC-100K & SICAP & WSSS4 & \textbf{Average} \\
    \midrule
Quilt-Net & 0.60(0.60) & 0.09(0.26) & \textbf{0.32}(0.40) & 0.33(0.42) \\
Pivot-Quilt & \textbf{0.65}(\textbf{0.61}) & \textbf{0.30}(\textbf{0.51}) & 0.30(\textbf{0.42}) & \textbf{0.42}(\textbf{0.51}) \\
  \midrule
KEP    & 0.61(0.60) & \textbf{0.53}(\textbf{0.44}) & 0.42(0.50) & 0.52(0.52) \\
Pivot-KEP & \textbf{0.77}(\textbf{0.74}) & 0.49(0.41) & \textbf{0.65}(\textbf{0.70}) & \textbf{0.63}(\textbf{0.62}) \\
  \bottomrule
\end{tabular}
}
  \caption{Matched zero-shot comparison of Quilt-Net versus Pivot-Quilt and KEP versus Pivot-KEP. Results are formatted as WF1(BAcc). Bold type denotes the higher reported value within each matched recipe.}
  \label{tab:ab1}
\end{table}

\begin{table*}[t]
  \centering
  \setlength{\tabcolsep}{1mm}
  {\small
  \begin{tabular}{@{}lccccccccccc@{}}
\toprule
Task & Quilt & CONCH & KEP & PathGen & PathGen-L & MUSK & Concept & Pheno & KEEP & Pivot-L & Pivot-H \\
\midrule
C100K  & 0.60/0.60 & 0.77/0.76 & 0.66/0.63 & 0.64/0.65 & 0.79/0.76 & 0.84/0.80 & 0.70/0.70 & 0.48/0.52 & \underline{0.90}/\underline{0.86} & 0.75/0.73 & \textbf{0.94}/\textbf{0.91} \\
SICAP  & 0.09/0.26 & 0.41/0.58 & 0.58/0.50 & 0.51/0.56 & 0.45/0.56 & 0.55/0.64 & 0.56/0.62 & 0.31/0.49 & 0.44/0.40 & \textbf{0.67}/\underline{0.70} & \underline{0.63}/\textbf{0.73} \\
WSSS4  & 0.32/0.40 & 0.61/0.66 & 0.53/0.61 & 0.61/0.59 & 0.57/0.62 & 0.59/0.68 & 0.68/0.72 & \underline{0.73}/\underline{0.73} & \textbf{0.74}/0.70 & \textbf{0.74}/\textbf{0.75} & 0.65/0.71 \\
BACH   & 0.36/0.43 & 0.56/0.61 & 0.64/0.63 & 0.61/0.65 & \underline{0.70}/\underline{0.72} & 0.50/0.56 & 0.59/0.63 & 0.41/0.48 & 0.63/0.67 & 0.61/0.61 & \textbf{0.82}/\textbf{0.82} \\
PNuke  & 0.59/0.59 & \underline{0.82}/\underline{0.82} & 0.76/0.76 & 0.76/0.76 & \textbf{0.86}/\textbf{0.86} & 0.81/0.81 & 0.79/0.79 & 0.60/0.65 & 0.74/0.76 & 0.62/0.65 & \textbf{0.86}/\textbf{0.86} \\
LC25   & 0.54/0.57 & 0.60/0.67 & 0.76/0.77 & 0.85/0.85 & 0.92/0.92 & 0.91/0.91 & 0.86/0.87 & 0.60/0.61 & \underline{0.94}/\underline{0.94} & 0.88/0.88 & \textbf{0.96}/\textbf{0.96} \\
SkinCa & 0.45/0.48 & 0.42/0.43 & 0.48/0.51 & 0.48/0.49 & 0.59/0.60 & 0.64/0.65 & 0.45/0.49 & 0.26/0.31 & \underline{0.70}/\underline{0.72} & 0.61/0.62 & \textbf{0.78}/\textbf{0.79} \\
MSI    & \underline{0.50}/0.50 & 0.36/0.47 & 0.36/0.50 & 0.35/0.49 & 0.45/\underline{0.52} & 0.42/0.47 & 0.42/0.50 & 0.48/0.48 & 0.37/0.50 & \textbf{0.57}/\textbf{0.57} & 0.37/0.49 \\
RenalC & 0.31/0.30 & 0.09/0.11 & 0.32/0.32 & 0.28/0.27 & 0.31/0.33 & 0.15/0.20 & 0.29/0.28 & 0.26/0.39 & 0.42/0.42 & \underline{0.43}/\underline{0.43} & \textbf{0.55}/\textbf{0.55} \\
\midrule
\textbf{Average} & 0.42/0.46 & 0.52/0.57 & 0.56/0.58 & 0.56/0.59 & 0.63/0.65 & 0.60/0.63 & 0.59/0.62 & 0.46/0.52 & \underline{0.65}/\underline{0.67} & \underline{0.65}/0.66 & \textbf{0.73}/\textbf{0.76} \\
\bottomrule
\end{tabular}
  }
  \caption{Zero-shot classification performance across nine patch-level tasks. Each cell reports WF1/BAcc. Quilt denotes Quilt-Net, KEP denotes KEP-16, Concept denotes ConceptCLIP, and Pheno denotes PhenoLIP. C100K, PNuke, LC25, SkinCa, MSI, and RenalC denote CRC-100K, PanNuke, LC25000, SkinCancer, CRC-MSI, and RenalCell, respectively. Bold type denotes the highest reported value and underlining denotes the second-highest value.}
  \label{tab:single}
\end{table*}

\subsection{Ablation Studies}
\label{sec:ablation}
All component studies are conducted on the development-scale Pivot-Quilt configuration with fixed data, backbone, and evaluation protocol.
They explain the effect of changing one design choice at a time around the fixed Pivot default, rather than performing dataset-specific retuning.
The same objectives, aggregation rule, $w_1=w_2=1$, and $K=3$ are frozen for Pivot-KEP, PivotP, Pivot-L, and Pivot-H; scaled runs and six expanded tasks are therefore transfer evaluations, not further component-selection experiments.

\paragraph{Weighting additional loss components.}
Figure~\ref{fig:ablation-summary}(a) varies $w_1,w_2$ in Equation~\eqref{eq:context_loss}. The equal-weight IOC--VOC setting records the highest joint average, 0.42 WF1/0.51 BAcc; removing IOC lowers it to 0.35/0.37, and removing VOC lowers it to 0.32/0.40. Moderate reductions retain part of the gain, showing that the conclusion is not tied to a narrow numerical optimum.
A Text-Ontology Contrastive (TOC) variant that aligns captions and ontology narrations improves WF1 on two tasks but lowers both averages, consistent with captions providing incomplete ontology targets.

\paragraph{Calibrated cross-encoder aggregation.}
Figure~\ref{fig:ablation-summary}(b) compares the aggregation with each source alone: it obtains 0.42/0.51 average WF1/BAcc versus 0.39/0.45 for the strongest individual source.
Continuous quantile-score aggregation can preserve complementary evidence from different encoder rankings without requiring their top-$K$ assignments to agree exactly.

\paragraph{Number of retrieved ontologies.}
With all else fixed, Figure~\ref{fig:ablation-summary}(c) shows that $K=3$ records the highest average WF1/BAcc, 0.42/0.51, among $K\in\{1,3,5,7\}$. $K=1$ supplies only one auxiliary target, whereas larger values introduce deeper-rank narrations whose strict relevance declines in the physician review.
We therefore fix $K=3$ after this development-scale ablation and use it unchanged for Pivot-KEP, PivotP, Pivot-L, and Pivot-H.

\paragraph{Mechanism controls.}
Additional controls produce substantial performance drops when retrieved ontologies are replaced with random entries, the original captions are removed, or captions are randomly reassigned for half of the training pairs. Together, these results support that Pivot benefits from both image-conditioned ontology assignments and preserved image--caption correspondence, rather than from generic additional text alone. Appendix Section~\ref{sec:supp_abl} reports the ablations in Tables~\ref{tab:supp_loss_weights}--\ref{tab:supp_retrieval_count} and the controls in Table~\ref{tab:supp_mechanism_controls}.

\subsection{Data Efficiency of Pivot}
We train PivotP on 223,169 public PathCap pairs~\cite{sun_pathasst_2024} using the KEP-16 OpenAI CLIP/ViT-B-16 visual encoder and fine-tuned BioMedBert text encoder.

\begin{table}[t]
  \centering
  \setlength{\tabcolsep}{1mm}
  {\small
  \begin{tabular}{@{}lcccc@{}}
    \toprule
Model & CRC-100K & SICAP & WSSS4 & \textbf{Average} \\
    \midrule
KEP-16 & 0.66(0.63) & 0.58(0.50) & 0.53(0.61) & 0.59(0.58) \\
CONCH  & \textbf{0.77}(\textbf{0.76}) & 0.41(\textbf{0.58}) & \underline{0.61}(\underline{0.66}) & \underline{0.60}(\underline{0.66}) \\
PathGen & 0.64(0.65) & 0.51(0.56) & \underline{0.61}(0.59) & 0.58(0.60) \\
\textbf{PivotP} & \underline{0.74}(\underline{0.72}) & \textbf{0.62}(\underline{0.57}) & \textbf{0.64}(\textbf{0.71}) & \textbf{0.67}(\textbf{0.67}) \\
  \bottomrule
\end{tabular}
}
  \caption{Zero-shot classification comparison of PivotP, KEP-16, CONCH, and PathGen-CLIP. Results are formatted as WF1(BAcc). Bold type denotes the highest reported value and underlining denotes the second-highest value.}
  \label{tab:efficiency}
\end{table}

Despite using fewer public pairs than CONCH's larger proprietary corpus, PivotP records the highest three-task average point estimates in Table~\ref{tab:efficiency}.
This is model-level data-efficiency evidence; Table~\ref{tab:ab1} provides the controlled evidence for Pivot itself.

\section{Scaling Up Pivot}

\begin{figure}[t]
  \centering
  \includegraphics[width=\linewidth]{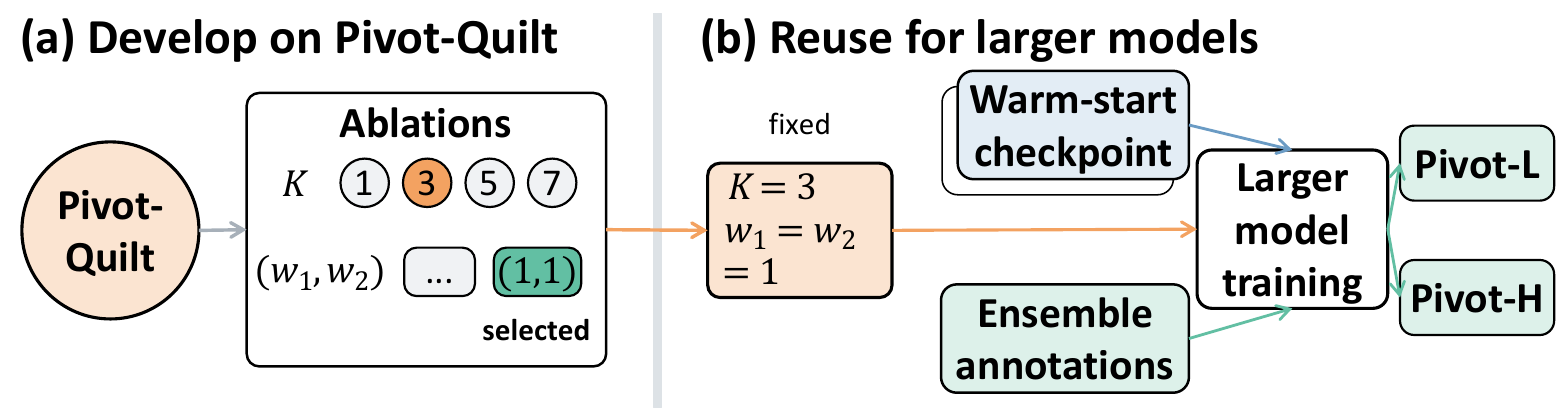}
  \caption{Cross-scale transfer protocol. The objectives, calibrated cross-encoder aggregation, $w_1=w_2=1$, and $K=3$ are fixed after the Pivot-Quilt development study and transferred to warm-started Pivot-L/H without scaled-model or task-specific retuning.}
  \label{fig:hyperparameter-transfer}
\end{figure}

Figure~\ref{fig:hyperparameter-transfer} summarizes the development-to-scale transfer used for the larger Pivot models.
We combine public Quilt-1M, PathCap, and PathGen-1.6M~\cite{sun_pathgen-16m_2024} into 2.9M training pairs, retaining source-inherited repetitions without custom deduplication.
An MD5 audit finds no exact overlap with any downstream ROI image.

Pivot-L was initialized from OpenAI's CLIP/ViT-L-16-336px checkpoint, while Pivot-H aligns the UNI2-H visual encoder~\cite{chen2024uni} with BioMedBert-large~\cite{pubmedbert}.
On 2 nodes with 8*A6000 GPUs each, Pivot-L/H use global batches 1,024/576, Adam with constant learning rate, and train for 4/2 epochs.
Both transfer $w_1=w_2=1$ and $K=3$ from Pivot-Quilt without scaled-model or task-specific retuning. The objectives and calibrated cross-encoder aggregation are also unchanged, so Pivot-L/H test whether one fixed Pivot recipe transfers across scale; they are not model-size ablations used to select the method.

We evaluate nine patch-level tasks: the development suite plus BACH~\cite{ARESTA2019122}, PanNuke~\cite{10.1007/978-3-030-23937-4_2}, LC25000~\cite{borkowski2019lungcoloncancerhistopathological}, SkinCancer~\cite{10.3389/fonc.2022.1022967}, CRC-MSI~\cite{kather_2019_2530835}, and RenalCell~\cite{brummer2022integrative,brummer_computational_2023}.
The first three use ensemble prompts and the rest use single prompts (see the accompanying code); the latter six were never used for selection and yield Pivot-L/H averages of 0.62/0.63 and 0.72/0.75 WF1/BAcc.

Table~\ref{tab:single} compares Quilt-Net~\cite{ikezogwo_quilt-1m_2023}, CONCH~\cite{lu_visual-language_2024}, PathGen-CLIP(-L)~\cite{sun_pathgen-16m_2024}, KEP-16~\cite{zhou_knowledge-enhanced_2024}, MUSK~\cite{xiang_visionlanguage_2025}, ConceptCLIP~\cite{nie2025conceptclip}, PhenoLIP~\cite{liang_phenolip_2026}, KEEP~\cite{zhou_keep_2026}, and Pivot.
As architectures and pretraining differ, it measures model competitiveness, whereas matched Table~\ref{tab:ab1} isolates Pivot's effect.
Pivot-H records the highest average WF1/BAcc at 0.73/0.76; KEEP and Pivot-L obtain 0.65/0.67 and 0.65/0.66, respectively.
Appendix Section~\ref{sec:linear_probe} (Table~\ref{tab:linear_probe}) reports 12-task linear-probe results and Section~\ref{sec:supp_wsi} (Tables~\ref{tab:wsi}--\ref{tab:wsi_supervised}) reports slide-aggregation transfer across three WSI cohorts; these experiments evaluate ROI-level CLIP models' transferability rather than WSI-level alignment or MIL training.

\section{Discussion}

\paragraph{Why Pivot works.}
For 300 randomly sampled Pivot-Quilt training images, two physicians independently reviewed up to five narrations.
Under a strict dual-review agreement criterion, 279/300 top-1 (93.0\%), 657/900 cumulative top-3 (73.0\%), and 984/1,500 cumulative top-5 pairs (65.6\%) were fully relevant.
The complement pools every case without two fully-relevant ratings, including reviewer disagreement, and is not a false-assignment rate; Appendix Section~\ref{sec:supp_human} gives the rubric and category counts (Tables~\ref{tab:supp_physician_confusion} and~\ref{tab:supp_physician_rank}).
Its rank-wise decline and the $K$ ablation support a small auxiliary set with captions retained and VOC self-pairs excluded.

\paragraph{Computational overhead.}
The three offline retrieval encoders each cost about one target-model epoch.
Per batch, Pivot adds $BK$ text encodings beyond $B$ captions, increasing text memory and computation but not visual encodings; GPU time rises about 20\%--25\% per epoch (Pivot-Quilt: 8.6 vs. 7.2 hours, 19\% end-to-end), still below LLM caption-regeneration cost.

\paragraph{Limitations.}
The current ontology bank is cancer-centered and treats entries independently, so broad tissue states, benign structures, and molecular phenotypes may be covered only indirectly. Retrieval assignments are fixed before training and inevitably include imperfect matches, while zero-shot performance also depends on how evaluation labels are expressed to the text encoder. Pivot therefore should not be expected to improve every task or model scale uniformly. Broader graph-structured ontologies, adaptive retrieval, and assignment-noise handling remain important directions.

\section{Conclusion}
Pivot retrieves image-relevant pathology ontologies and uses their narrations as auxiliary targets while preserving captions.
IOC grounds images to multiple ontology narrations, VOC aligns non-self images sharing ontologies, and calibrated cross-encoder aggregation supports retrieval from 4,208 entries without specialized model modules.
Pivot improves average zero-shot point estimates in two matched recipes; Pivot-H achieves the highest reported nine-task average, while PivotP shows data efficiency with 223,169 public pairs.
Limitations include incomplete ontology coverage, isolated ontology entries, offline retrieval, and $BK$ extra text encodings; future work should broaden and structure the ontology, reduce costs, and improve robustness to imperfect assignments.

\section*{Acknowledgments}
Lei Chen's work is partially supported by National Key Research and Development Program of China Grant No. 2023YFF0725100, National Science Foundation of China (NSFC) under Grant No. U22B2060, Guangdong-Hong Kong Technology Innovation Joint Funding Scheme Project No. 2024A0505040012, Guangdong Provincial Key Lab of Intelligent Polyethylene Material R\&D \& Automated Design (No. 2026B1212020014), Guangdong Basic and Applied Basic Research Foundation Project (No. 2025B1515130003), University Key Laboratories of Guangdong Province (No. AGP2026P0470), the Hong Kong RGC GRF Project 16213620, RIF Project R6020-19, AOE Project AoE/E-603/18, Theme-based project TRS T41-603/20R, CRF Project C2004-21G, Key Areas Special Project of Guangdong Provincial Universities 2024ZDZX1006, Guangdong Province Science and Technology Plan Project 2023A0505030011, Guangzhou municipality big data intelligence key lab, 2023A03J0012, Hong Kong ITC ITF grants MHX/078/21 and PRP/004/22FX, Hong Kong ITC TC-SKLCRCC26EG01, Zhujiang scholar program 2021JC02X170, Microsoft Research Asia Collaborative Research Grant, HKUST-Webank joint research lab, 2025 HKUST Shenzhen-Hong Kong Collaborative Innovation Institute Green Sustainability Special Fund from Shui On Xintiandi and the InnoSpace GBA, and HKUST(GZ) - CMCC(Guangzhou Branch) Metaverse Joint Innovation Lab under Grant No. P00659.

{\small
\bibliography{references}
}
\newpage
\section*{\LARGE Technical Appendix}
\setcounter{secnumdepth}{2}
\setcounter{section}{0}
\setcounter{equation}{0}
\setcounter{table}{0}
\setcounter{figure}{0}
\setcounter{algorithm}{0}
\raggedbottom
\widowpenalty=10000
\clubpenalty=10000

\section{WSI classification}
\label{sec:supp_wsi}
\subsection{WSI zero-shot classification}
We evaluate zero-shot WSI classification on the COADREAD (COAD) and BRCA cohorts from The Cancer Genome Atlas (TCGA), together with the CAMELYON16 breast-cancer lymph-node metastasis challenge test set~\citep{ehteshami_2017_diagnostic}.
For COAD and BRCA, we use the dataset version and annotations developed by \citet{Han2025mscpt}.

Because the TCGA cohorts do not provide official test splits, we evaluate all available COAD and BRCA slides without task-specific training or split selection.
For CAMELYON16, we use its official independent test set.
The resulting evaluation cohorts contain 599 COAD, 129 CAMELYON16, and 1,098 BRCA WSIs.
The zero-shot evaluation procedure was adapted from CONCH~\citep{lu_visual-language_2024}, using the public checkpoints included in our comparison~\citep{sun_pathgen-16m_2024,sun2025cpath,xiang_visionlanguage_2025,liang_phenolip_2026,zhou_keep_2026}.
WSIs are processed at $20\times$ magnification, with foreground tissue identified by Otsu thresholding following Mi-Zero~\citep{Lu_2023_CVPR}.
The three WSI tasks use the same prompt ensemble as the development suite, with class names specific to each task.

No slide-level labels from these WSI tasks were used for training; Pivot was trained on image patches and evaluated here with slide-level aggregation.

We tracked the metrics of accuracy (Acc) and weighted F1 score (WF1).
The results are shown in Table~\ref{tab:wsi}.
Across the reported results, Pivot-H ties the highest COAD accuracy and records the highest BRCA accuracy, while Pivot-L ranks second on both CAMELYON16 metrics.
These results show that the frozen patch encoders can be used with slide-level aggregation for zero-shot recognition; they do not constitute WSI-level concept-alignment or MIL training.

\begin{table}[!htb]
  \centering
  \setlength{\tabcolsep}{2pt}
  \renewcommand{\arraystretch}{1.045}
  \small
  \begin{tabular*}{\linewidth}{@{\extracolsep{\fill}}llcccc@{}}
    \toprule
    Model & Metric & COAD & CAM16 & BRCA & Avg. \\
    \midrule
    \multirow[t]{2}{*}{CONCH}
    & Acc & 0.427 & 0.620 & 0.637 & 0.561 \\
    & WF1 & 0.434 & 0.488 & 0.646 & 0.523 \\
    \midrule
    \multirow[t]{2}{*}{PathGen-L}
    & Acc & 0.566 & 0.651 & 0.696 & 0.638 \\
    & WF1 & 0.588 & 0.541 & \textbf{0.701} & \textbf{0.610} \\
    \midrule
    \multirow[t]{2}{*}{CPath}
    & Acc & \textbf{0.730} & 0.620 & 0.682 & 0.677 \\
    & WF1 & \textbf{0.634} & 0.475 & 0.697 & 0.602 \\
    \midrule
    \multirow[t]{2}{*}{MUSK}
    & Acc & 0.337 & \textbf{0.783} & 0.579 & 0.566 \\
    & WF1 & 0.309 & \textbf{0.762} & 0.599 & 0.557 \\
    \midrule
    \multirow[t]{2}{*}{PhenoLIP}
    & Acc & 0.728 & 0.628 & 0.365 & 0.574 \\
    & WF1 & 0.617 & 0.492 & 0.303 & 0.471 \\
    \midrule
    \multirow[t]{2}{*}{KEEP}
    & Acc & 0.614 & 0.643 & 0.362 & 0.540 \\
    & WF1 & 0.620 & 0.526 & 0.351 & 0.499 \\
    \midrule
    \multirow[t]{2}{*}{\textbf{Pivot-L}}
    & Acc & 0.444 & 0.667 & 0.683 & 0.598 \\
    & WF1 & 0.468 & 0.656 & 0.618 & 0.581 \\
    \midrule
    \multirow[t]{2}{*}{\textbf{Pivot-H}}
    & Acc & \textbf{0.730} & 0.620 & \textbf{0.724} & \textbf{0.691} \\
    & WF1 & 0.623 & 0.475 & 0.664 & 0.587 \\
    \bottomrule
  \end{tabular*}
  \caption{Zero-shot WSI classification on TCGA COAD and BRCA and the CAMELYON16 challenge test set. \textbf{Bold} indicates the highest value, including ties.}
  \label{tab:wsi}
\end{table}

\subsection{WSI supervised classification}
We further evaluate supervised WSI classification on the same three tasks using two common slide-level MIL classifiers over patch features extracted by each visual encoder.
This setting complements the zero-shot evaluation by removing the text prompts at inference time and directly testing whether the learned visual representations remain useful after slide-level supervision.
Within each comparison, all encoders use the same MIL architecture, keeping the slide-level modeling choice controlled so that performance differences primarily reflect the transfer quality of their patch representations.
For each task, we randomly split the WSIs into 80\% training and 20\% test sets and repeat the complete random splitting and training procedure 10 times.
Each MIL classifier is retrained independently for every split for 5 epochs using Adam with $\beta_1=0.9$, $\beta_2=0.99$, and $\epsilon=10^{-8}$; the learning rate is held constant at $10^{-3}$ throughout training.
ABMIL and ACMIL use exactly the same 10 random train--test partitions and identical training hyperparameters.
We report the mean and standard deviation of Acc and WF1 over these 10 runs.

We first use the earlier and simpler attention-based deep multiple instance learning (ABMIL) method~\citep{pmlr-v80-ilse18a}, which learns a permutation-invariant attention-weighted aggregation of patch instances.
Table~\ref{tab:wsi_supervised_abmil} shows that Pivot-H ranks first on both metrics for all three tasks and in both aggregate columns.
Its average Acc and WF1 reach 85.2 and 81.8, respectively, exceeding the strongest non-Pivot averages, obtained by CONCH, by 2.5 and 3.2 percentage points.

\begin{table}[!htb]
  \centering
  \setlength{\tabcolsep}{1.3pt}
  \renewcommand{\arraystretch}{1.045}
  \small
  \begin{tabular*}{\linewidth}{@{\extracolsep{\fill}}llcccc@{}}
    \toprule
    Model & Metric & COAD & CAM16 & BRCA & Avg. \\
    \midrule
    \multirow[t]{2}{*}{CONCH}
    & Acc & 75.0{$\pm$0.0} & 93.9{$\pm$1.9} & 79.3{$\pm$0.6} & 82.7{$\pm$0.8} \\
    & WF1 & 64.3{$\pm$0.0} & 93.8{$\pm$1.9} & 77.8{$\pm$0.7} & 78.6{$\pm$0.9} \\
    \midrule
    \multirow[t]{2}{*}{PathGen-L}
    & Acc & 69.2{$\pm$0.0} & 72.3{$\pm$15.1} & 75.1{$\pm$1.1} & 72.2{$\pm$5.4} \\
    & WF1 & 56.6{$\pm$0.0} & 66.2{$\pm$20.2} & 72.4{$\pm$2.8} & 65.1{$\pm$7.7} \\
    \midrule
    \multirow[t]{2}{*}{CPath}
    & Acc & 72.5{$\pm$1.7} & 69.2{$\pm$0.0} & 79.7{$\pm$1.0} & 73.8{$\pm$0.9} \\
    & WF1 & 62.1{$\pm$0.0} & 56.6{$\pm$0.0} & 80.0{$\pm$0.4} & 66.2{$\pm$0.1} \\
    \midrule
    \multirow[t]{2}{*}{MUSK}
    & Acc & 74.2{$\pm$0.0} & 69.2{$\pm$0.0} & 77.2{$\pm$0.8} & 73.5{$\pm$0.3} \\
    & WF1 & 63.2{$\pm$0.0} & 56.6{$\pm$0.0} & 74.4{$\pm$2.9} & 64.7{$\pm$1.0} \\
    \midrule
    \multirow[t]{2}{*}{PhenoLIP}
    & Acc & 72.7{$\pm$1.9} & 60.0{$\pm$3.9} & 76.1{$\pm$1.5} & 69.6{$\pm$2.4} \\
    & WF1 & 61.2{$\pm$2.6} & 45.1{$\pm$4.8} & 73.7{$\pm$3.9} & 60.0{$\pm$3.7} \\
    \midrule
    \multirow[t]{2}{*}{KEEP}
    & Acc & 71.5{$\pm$0.8} & 91.5{$\pm$5.7} & 78.9{$\pm$1.5} & 80.7{$\pm$2.6} \\
    & WF1 & 59.8{$\pm$1.3} & 91.3{$\pm$5.9} & 78.0{$\pm$1.6} & 76.4{$\pm$2.9} \\
    \midrule
    \multirow[t]{2}{*}{\textbf{Pivot-L}}
    & Acc & 72.7{$\pm$1.0} & 86.2{$\pm$7.5} & 78.7{$\pm$0.9} & 79.2{$\pm$3.1} \\
    & WF1 & 66.1{$\pm$1.9} & 86.1{$\pm$7.5} & 78.5{$\pm$0.9} & 76.9{$\pm$3.4} \\
    \midrule
    \multirow[t]{2}{*}{\textbf{Pivot-H}}
    & Acc & \textbf{76.5{$\pm$2.3}} & \textbf{96.9{$\pm$2.9}} & \textbf{82.1{$\pm$1.9}} & \textbf{85.2{$\pm$2.4}} \\
    & WF1 & \textbf{66.3{$\pm$3.2}} & \textbf{96.9{$\pm$2.9}} & \textbf{82.1{$\pm$1.6}} & \textbf{81.8{$\pm$2.5}} \\
    \bottomrule
  \end{tabular*}
  \caption{Supervised WSI classification using ABMIL on TCGA COAD and BRCA and the CAMELYON16 challenge test set. Results are percentages reported as mean~$\pm$~standard deviation. \textbf{Bold} indicates the highest value.}
  \label{tab:wsi_supervised_abmil}
\end{table}

We next use ACMIL~\citep{zhang2024acmil}, which extends attention-based MIL with multiple-branch attention and stochastic top-$K$ instance masking to reduce excessive attention concentration on a small subset of patches.
As shown in Table~\ref{tab:wsi_supervised}, Pivot-H achieves the highest three-task averages, reaching 84.0 Acc and 80.4 WF1, and leads both metrics on COAD and BRCA.
Pivot-L performs best on CAMELYON16, attaining 95.4 Acc and 95.4 WF1, while remaining competitive on the two TCGA cohorts.
Taken together, a Pivot variant ranks first in every one of the six ACMIL dataset-metric comparisons, and Pivot-H ranks first in both aggregate columns.
Among the non-Pivot encoders, CONCH gives the strongest average results at 83.2 Acc and 79.5 WF1; Pivot-H improves these averages by 0.8 and 0.9 percentage points, respectively.

\begin{table}[!htb]
  \centering
  \setlength{\tabcolsep}{1.3pt}
  \renewcommand{\arraystretch}{1.045}
  \small
  \begin{tabular*}{\linewidth}{@{\extracolsep{\fill}}llcccc@{}}
    \toprule
    Model & Metric & COAD & CAM16 & BRCA & Avg. \\
    \midrule
    \multirow[t]{2}{*}{CONCH}
    & Acc & 76.7{$\pm$0.0} & 93.1{$\pm$2.9} & 79.8{$\pm$0.5} & 83.2{$\pm$1.1} \\
    & WF1 & 66.5{$\pm$0.0} & 93.0{$\pm$3.0} & 79.1{$\pm$0.8} & 79.5{$\pm$1.3} \\
    \midrule
    \multirow[t]{2}{*}{PathGen-L}
    & Acc & 75.0{$\pm$0.0} & 80.8{$\pm$15.4} & 77.1{$\pm$1.3} & 77.6{$\pm$5.6} \\
    & WF1 & 64.3{$\pm$0.0} & 79.6{$\pm$16.3} & 77.6{$\pm$1.0} & 73.8{$\pm$5.7} \\
    \midrule
    \multirow[t]{2}{*}{CPath}
    & Acc & 74.2{$\pm$0.0} & 61.5{$\pm$0.0} & 78.6{$\pm$1.1} & 71.5{$\pm$0.4} \\
    & WF1 & 63.2{$\pm$0.0} & 48.0{$\pm$2.3} & 79.3{$\pm$0.8} & 63.5{$\pm$1.0} \\
    \midrule
    \multirow[t]{2}{*}{MUSK}
    & Acc & 67.5{$\pm$0.0} & 64.6{$\pm$1.5} & 73.6{$\pm$1.8} & 68.6{$\pm$1.1} \\
    & WF1 & 54.4{$\pm$0.0} & 51.7{$\pm$0.0} & 71.5{$\pm$6.6} & 59.2{$\pm$2.2} \\
    \midrule
    \multirow[t]{2}{*}{PhenoLIP}
    & Acc & 71.0{$\pm$2.3} & 54.6{$\pm$4.5} & 70.4{$\pm$7.0} & 65.3{$\pm$4.6} \\
    & WF1 & 59.0{$\pm$3.1} & 38.7{$\pm$5.3} & 67.9{$\pm$6.2} & 55.2{$\pm$4.8} \\
    \midrule
    \multirow[t]{2}{*}{KEEP}
    & Acc & 71.5{$\pm$0.8} & 91.5{$\pm$1.5} & 79.0{$\pm$1.9} & 80.7{$\pm$1.4} \\
    & WF1 & 59.8{$\pm$1.3} & 91.5{$\pm$1.5} & 79.1{$\pm$1.7} & 76.8{$\pm$1.5} \\
    \midrule
    \multirow[t]{2}{*}{\textbf{Pivot-L}}
    & Acc & 71.0{$\pm$0.6} & \textbf{95.4{$\pm$2.9}} & 80.4{$\pm$0.6} & 82.2{$\pm$1.4} \\
    & WF1 & 64.2{$\pm$1.0} & \textbf{95.4{$\pm$2.9}} & 80.1{$\pm$0.7} & 79.9{$\pm$1.5} \\
    \midrule
    \multirow[t]{2}{*}{\textbf{Pivot-H}}
    & Acc & \textbf{76.8{$\pm$1.9}} & 93.9{$\pm$4.6} & \textbf{81.3{$\pm$1.0}} & \textbf{84.0{$\pm$2.5}} \\
    & WF1 & \textbf{66.8{$\pm$2.5}} & 93.5{$\pm$5.0} & \textbf{81.0{$\pm$1.0}} & \textbf{80.4{$\pm$2.8}} \\
    \bottomrule
  \end{tabular*}
  \caption{Supervised WSI classification using ACMIL on TCGA COAD and BRCA and the CAMELYON16 challenge test set. Results are percentages reported as mean~$\pm$~standard deviation. \textbf{Bold} indicates the highest value.}
  \label{tab:wsi_supervised}
\end{table}

Across both MIL classifiers, the consistent coverage of COAD, BRCA, and the independent CAMELYON16 challenge shows that the overall advantage is not driven by a single dataset, metric, or slide-level aggregator.
The supervised visual-only results therefore show that the benefits of ontology-enhanced pretraining are not confined to prompt-based zero-shot scoring and also transfer to downstream slide-level learning.

\section{Details about ontologies}
\label{sec:supp_ont}
Each ontology entry consists of a pathology term together with several curated descriptions and aliases, following the ontology construction of \citet{zhou_knowledge-enhanced_2024}.
An example is shown in Table \ref{tab:ont}.

These long-form narrations are curated independently of the downstream prompt templates and class-name lists; downstream labels are not used to construct or select ontology narrations.

\begin{table}[!htb]
  \centering
  \small
  \begin{tabular}{@{}p{\linewidth}@{}}
    \toprule
    \textbf{Narrations}\\
    \midrule
    classic variant of papillary thyroid carcinoma is characterized by 2 cardinal features: the presence of true papillae defined as papillae with a central vascular core, nuclear features in the overlying epithelial cells defined by nuclear enlargement, nuclear membrane irregularity and a distinct chromatin pattern\\
    \addlinespace
    Characterized by 2 cardinal features: The presence of true papillae defined as finger-like projection with a fibrovascular core, The lining cells show nuclear features of papillary carcinoma, defined as 1) nuclear enlargement, 2) nuclear membrane irregularity and 3) chromatin clearing. Lack diagnostic features of other aggressive variants (e.g., tall cell variant, columnar variant and hobnail variant). Other histologic findings that may be present include: Psammoma bodies: laminated microcalcification, common in classic variant, Prominent cystic degeneration / cystic change, Ossification or dystrophic calcification.\\
    \addlinespace
    Cytology sample shows nuclear features of papillary thyroid carcinoma: oval nuclei, nuclear overlapping, nuclear membrane irregularity, powdery chromatin, chromatin margination, nuclear grooves and nuclear pseudoinclusions. In classic variant, large papillary projections may be seen in cytology samples.\\
    \midrule
    \textbf{Aliases}\\
    papillary thyroid carcinoma classic, papillary carcinoma, conventional type (variant), papillary carcinoma, usual type (variant).\\
    \bottomrule
  \end{tabular}
  \caption{Example of an ontology entry for the classic variant of papillary thyroid carcinoma.}
  \label{tab:ont}
\end{table}

\section{Algorithmic Specification}
\label{sec:supp_algorithms}

Pivot has one offline stage and one training stage.
Algorithm~\ref{alg:supp_retrieval} specifies calibrated cross-encoder ontology assignment, including the numerical fallback used for degenerate score distributions.
Algorithm~\ref{alg:supp_batch} makes the occurrence-level indexing and IOC/VOC targets explicit, and Algorithm~\ref{alg:supp_training} places this batch construction inside the complete training loop.
Together, the algorithms clarify which quantities are fixed before training and which are resampled or optimized at every epoch.

Algorithm~\ref{alg:supp_retrieval} is executed offline only on pretraining images; the retrieval encoders are never updated by $\mathcal{L}_{\mathrm{Pivot}}$.
Algorithm~\ref{alg:supp_batch} is rerun when an image is encountered in each epoch, so narration texts are resampled while the retrieved ontology identities remain fixed.
The original captions $T_u$ remain in the ITC branch and are never replaced or concatenated with the sampled ontology narrations.

\begin{algorithm}[!htb]
\small
\caption{Offline calibrated ontology assignment}
\label{alg:supp_retrieval}
{\raggedright
\textbf{Input}: Pretraining set $\mathcal{D}=\{(I_u,T_u)\}$; ontology entries $\{\Omega_i\}$ with narrations $\{T_{\Omega_i,j}\}_{j=1}^{n_i}$; frozen retrieval encoders $\mathcal{M}$; retrieval count $K$\par
\textbf{Output}: Image-wise ontology assignments $\{\hat{\Omega}_{I_u}\}$\par}
\begin{algorithmic}[1]
\FOR{each retrieval encoder $m\in\mathcal{M}$}
  \STATE Compute $z_u^m=g_v^m(I_u)$ for every pretraining image $I_u$
  \STATE Compute $z_{\Omega_i,j}^m=g_t^m(T_{\Omega_i,j})$ for every ontology narration
  \FOR{each ontology entry $\Omega_i$}
    \FOR{each pretraining image $I_u$}
      \STATE $c_m(I_u,\Omega_i)\gets\max_j\cos(z_u^m,z_{\Omega_i,j}^m)$
      \STATE $s_m(I_u,\Omega_i)\gets\bigl(c_m(I_u,\Omega_i)+1\bigr)/2$
    \ENDFOR
    \STATE $S_{m,i}\gets\{s_m(I_u,\Omega_i)\}_u$; compute its $\bar{s}$ and $\sigma^2$ in double precision
    \STATE $\mathtt{valid}\gets\bigl(0<\sigma^2<\bar{s}(1-\bar{s})\bigr)$
    \IF{$\mathtt{valid}$}
      \STATE Compute $\alpha_{m,i}$ and $\beta_{m,i}$ by the method-of-moments equations in the main paper
      \STATE $\mathtt{valid}\gets\mathtt{valid}$ and both parameters are finite and positive
    \ENDIF
    \IF{$\mathtt{valid}$}
      \STATE $s'_m(I_u,\Omega_i)\gets F_{\alpha_{m,i},\beta_{m,i}}(s_m(I_u,\Omega_i))$ for every $I_u$
    \ELSE
      \STATE $s'_m(I_u,\Omega_i)\gets\widetilde{F}(s_m(I_u,\Omega_i))$ using tie-aware midranks in $S_{m,i}$
    \ENDIF
  \ENDFOR
\ENDFOR
\FOR{each pretraining image $I_u$}
  \STATE $S^*(I_u,\Omega_i)\gets\sum_{m\in\mathcal{M}}s'_m(I_u,\Omega_i)$ for every $\Omega_i$
  \STATE $\hat{\Omega}_{I_u}\gets\operatorname{TopK}_{\Omega_i}S^*(I_u,\Omega_i)$
\ENDFOR
\STATE \textbf{return} $\{\hat{\Omega}_{I_u}\}$
\end{algorithmic}
\end{algorithm}

\begin{algorithm}[!htb]
\small
\caption{Ontology-in-batch sampling and target construction}
\label{alg:supp_batch}
{\raggedright
\textbf{Input}: Mini-batch $\{(I_u,T_u)\}_{u=1}^{B}$; assignments $\{\hat{\Omega}_{I_u}\}$; narration banks $\{T_{\Omega_i,j}\}_{j=1}^{n_i}$\par
\textbf{Output}: Sampled occurrence collection $\mathcal{A}$; normalized targets $q$, $\bar q$, and $\rho$; valid VOC rows $\mathcal{U}$\par}
\begin{algorithmic}[1]
\STATE Initialize the indexed collection $\mathcal{A}\gets\varnothing$ and occurrence index $a\gets0$
\FOR{$u=1,\ldots,B$}
  \FOR{each $\Omega_i\in\hat{\Omega}_{I_u}$}
    \STATE Sample $j$ uniformly from $\{1,\ldots,n_i\}$
    \STATE $a\gets a+1$; append $A_a\gets T_{\Omega_i,j}$ and record $\omega(A_a)\gets\Omega_i$
  \ENDFOR
\ENDFOR
\STATE $M\gets a=BK$; retain all $M$ occurrences even when ontology entries or narration strings repeat
\FOR{$u=1,\ldots,B$ and $a=1,\ldots,M$}
  \STATE Set $t_{u,a}\gets1$ if $\omega(A_a)\in\hat{\Omega}_{I_u}$, and $t_{u,a}\gets0$ otherwise
\ENDFOR
\STATE $q_{u,a}\gets t_{u,a}/\sum_{a'}t_{u,a'}$ for every image row $u$
\STATE $\bar q_{u,a}\gets t_{u,a}/\sum_{u'}t_{u',a}$ for every narration-occurrence column $a$
\FOR{$u=1,\ldots,B$ and $v=1,\ldots,B$}
  \STATE Set $r_{u,v}\gets1$ if $u\neq v$ and $\hat{\Omega}_{I_u}\cap\hat{\Omega}_{I_v}\neq\varnothing$; otherwise set $r_{u,v}\gets0$
\ENDFOR
\STATE $\mathcal{U}\gets\{u:\sum_{v\neq u}r_{u,v}>0\}$
\FOR{each $u\in\mathcal{U}$ and each $v\neq u$}
  \STATE $\rho_{u,v}\gets r_{u,v}/\sum_{v'\neq u}r_{u,v'}$
\ENDFOR
\STATE \textbf{return} $\mathcal{A},q,\bar q,\rho,\mathcal{U}$
\end{algorithmic}
\end{algorithm}

\begin{algorithm}[!htb]
\small
\caption{Complete Pivot training pipeline}
\label{alg:supp_training}
{\raggedright
\textbf{Input}: $\mathcal{D}$; ontology library; frozen retrieval encoders $\mathcal{M}$; trainable $f_v,f_t$ and temperature $\tau$; $K,w_1,w_2$; number of epochs $E$; Adam optimizer\par
\textbf{Output}: Trained $f_v,f_t$ and $\tau$\par}
\begin{algorithmic}[1]
\STATE Compute $\{\hat{\Omega}_{I_u}\}$ once with Algorithm~\ref{alg:supp_retrieval}
\STATE Keep $\mathcal{M}$ and $\{\hat{\Omega}_{I_u}\}$ fixed throughout Pivot training
\FOR{$e=1,\ldots,E$}
  \FOR{each mini-batch $\{(I_u,T_u)\}_{u=1}^{B}$ sampled from $\mathcal{D}$}
    \STATE Obtain $\mathcal{A},q,\bar q,\rho,\mathcal{U}$ with Algorithm~\ref{alg:supp_batch}
    \STATE Compute $\mathcal{L}_{\mathrm{ITC}}$ from the $B$ original image-caption pairs
    \STATE Compute $\mathcal{L}_{\mathrm{IOC}}$ from the $B$ images, $M=BK$ narration occurrences, $q$, and $\bar q$
    \IF{$\mathcal{U}=\varnothing$}
      \STATE $\mathcal{L}_{\mathrm{VOC}}\gets0$
    \ELSE
      \STATE Compute $\mathcal{L}_{\mathrm{VOC}}$ from the image embeddings, $\rho$, and rows $u\in\mathcal{U}$
    \ENDIF
    \STATE $\mathcal{L}_{\mathrm{Pivot}}\gets\mathcal{L}_{\mathrm{ITC}}+w_1\mathcal{L}_{\mathrm{IOC}}+w_2\mathcal{L}_{\mathrm{VOC}}$
    \STATE Update the parameters of $f_v,f_t$, and $\tau$ with Adam
  \ENDFOR
\ENDFOR
\STATE \textbf{return} $f_v,f_t,\tau$
\end{algorithmic}
\end{algorithm}

\section{Implementation and Data Hygiene}
\label{sec:supp_impl}

\paragraph{Beta-CDF rationale and safeguards.}
For each encoder-ontology pair, cosine scores are first mapped to $[0,1]$, and their mean and variance are accumulated in double precision.
This bounded interval is the natural support of a Beta distribution. Its two parameters can represent symmetric or skewed score distributions with different concentrations and boundary behavior, matching the prior that encoder-ontology pairs differ in score location and concentration on a shared bounded support.
The method-of-moments Beta CDF therefore provides a simple monotone quantile transform that adapts to pair-specific score shape without learning calibration parameters. We do not claim that Beta is uniquely optimal.
The framework does not rely on Beta specifically: any pairwise estimated monotone CDF or rank-normalization rule that preserves within-pair ordering and maps heterogeneous scores to comparable quantiles can be used.
We use the method-of-moments Beta fit only when $0<\sigma^2<\bar{s}(1-\bar{s})$ and the resulting $\alpha$ and $\beta$ are finite and positive.
If these conditions fail, including constant-score and numerically degenerate cases, we replace the parametric CDF with a tie-aware empirical CDF.
For $N$ scores, let $r_{\min}(s)$ and $r_{\max}(s)$ denote the smallest and largest one-indexed ranks occupied by value $s$.
The fallback quantile is
\begin{equation}
\label{eq:supp_midrank}
\widetilde{F}(s)=\frac{\tfrac{1}{2}\left(r_{\min}(s)+r_{\max}(s)\right)-\tfrac{1}{2}}{N}.
\end{equation}
This midrank rule handles ties, remains strictly inside $[0,1]$, preserves within-pair ordering, and introduces no additional tunable hyperparameter.

\paragraph{Batch construction and preprocessing.}
At every epoch, one narration is independently resampled for each of the $K$ retrieved ontologies of every image.
A batch of $B$ images therefore contains $M=BK$ ontology narration occurrences in addition to the $B$ original captions.
Repeated ontology entries and identical narration strings are retained as separate occurrences and are not deduplicated within the batch.
Images are resized and center-cropped without stochastic augmentation; ViT-B and ViT-L use $336\times336$ inputs, while ViT-H uses $224\times224$ inputs.
Text after the first 77 tokens is discarded, and all image and text embeddings are $L_2$-normalized before similarity or contrastive-logit computation.

\paragraph{Optimization and infrastructure.}
Unless explicitly stated otherwise, all pretraining and zero-shot results in the main experiments use random seed 0.
The multi-GPU experiments used two compute nodes with eight 48-GB NVIDIA RTX A6000 GPUs per node.
All reported pretraining recipes and model scales use Adam with a learning rate of $10^{-4}$, $(\beta_1,\beta_2)=(0.9,0.99)$, $\epsilon=10^{-8}$, zero weight decay, and a constant learning-rate schedule.
Pivot-Quilt uses a global batch size of 4,096 and trains for 15 epochs; the matched KEP recipe uses one 48-GB A6000, batch size 256, and the same 15-epoch duration.
Pivot-L and Pivot-H use the same infrastructure with global batch sizes of 1,024 and 576 and train for four and two epochs, respectively.
The software environment uses Python 3.10.12, CUDA 12.8, and PyTorch 2.1.0.
The unit loss weights and $K=3$ are selected once from the Pivot-Quilt development ablations because they record the highest joint averages among the tested settings. They are transferred unchanged to Pivot-KEP, PivotP, Pivot-L, and Pivot-H and are not fitted separately to downstream tasks.

\paragraph{Corpus composition and overlap audit.}
Offline ontology retrieval is applied only to pretraining images; no downstream image, label, or prompt is used for ontology assignment or model training.
The frozen retrieval encoders are public pathology VL checkpoints whose source publications treat these benchmarks as downstream evaluations. Pivot does not fine-tune the retrievers or pass any evaluation image through them during ontology assignment.
When constructing the 2.9M-pair corpus, we retain repeated pairs inherited from and shared across the cited public sources rather than applying a custom deduplication stage.
To separate such within-training repetition from evaluation leakage, we computed image MD5 hashes for the complete training corpus and every downstream ROI evaluation dataset.
No exact image hash was shared between the training corpus and any downstream ROI evaluation image.

\paragraph{Training overhead.}
Standard contrastive training encodes $B$ captions per batch, whereas Pivot additionally encodes $BK$ ontology narration occurrences.
These extra sequences incur both text-side activation-memory and computation overhead; they do not add another visual-encoder pass.
Each of the three frozen retrieval encoders incurs an offline cost approximately equal to one epoch of target-model training.
Measured end-to-end GPU time increases by approximately 20\%--25\% per epoch, with Pivot-Quilt requiring 8.6 hours compared with 7.2 hours for Quilt.

\paragraph{Evaluation metrics.}
Accuracy is the fraction of correctly classified samples, balanced accuracy is the arithmetic mean of per-class recall, and weighted F1 is the mean of per-class F1 weighted by class support.
We report balanced accuracy and weighted F1 for patch-level tasks to account for class imbalance, and accuracy and weighted F1 for the WSI tasks.

\paragraph{Coverage-related limitations.}
The ontology bank is centered on cancer terminology and descriptive pathology entities, so some downstream labels can be represented only indirectly by retrieved narrations and retained captions.
This limitation is most relevant for tasks whose labels denote broad tissue states, benign structures, or molecular status rather than tumor entities.
For such cases, zero-shot classification can depend on how well the label text is aligned with both the trained text encoder and the visual evidence, even when the frozen visual representation remains linearly separable.
We therefore treat task-specific zero-shot regressions as limitations of the current ontology/text interface rather than as evidence that the visual encoder has collapsed.

For CRC-MSI specifically, Pivot-H/Pivot-L obtain 0.37/0.49 and 0.57/0.57 zero-shot WF1/BAcc, while their 10-run linear-probe BAccs are much closer at 73.3$\pm$0.4 and 75.2$\pm$0.6. This diagnostic rules out a complete collapse of the frozen visual representation, but it does not identify whether the zero-shot gap comes from prompt wording, text-space alignment, ontology coverage, or their interaction; we therefore do not assign a single causal explanation.

\section{Warm-started ontology assignment}
\label{sec:supp_warmstart}

The main experiments assign image-wise ontologies with frozen PathGen-CLIP, CONCH, and MUSK encoders.
Here, we provide the warm-start comparison that motivates this design.
All variants follow the same Pivot-Quilt training recipe, prompt-ensemble evaluation protocol, and ontology retrieval count $K=3$ used in the main experiments.
The only difference is the source used to assign top-$K$ positive ontologies before Pivot training.

The cold-started baseline first trains a bootstrap CLIP model on the original image-caption pairs and then uses that model for ontology retrieval.
The warm-started variants instead use pretrained pathology VL encoders directly.
Because their embedding spaces have different score distributions, the calibrated aggregation variant applies the Beta-CDF transform described in the main paper before summing cross-encoder scores.

\begin{table}[!htb]
  \centering
  \setlength{\tabcolsep}{1.5pt}
  \small
  \begin{tabular*}{\linewidth}{@{\extracolsep{\fill}}lcccc@{}}
    \toprule
    Source & CRC-100K & SICAP & WSSS4 & \textbf{Average} \\
    \midrule
    Cold-started & 0.62(\textbf{0.61}) & 0.27(0.28) & 0.30(0.41) & 0.40(0.43) \\
    PathGen & 0.55(0.52) & 0.26(0.39) & 0.27(0.35) & 0.36(0.42) \\
    CONCH   & 0.58(0.54) & 0.25(0.43) & 0.28(0.31) & 0.37(0.43) \\
    MUSK    & 0.62(0.58) & 0.29(0.48) & 0.26(0.30) & 0.39(0.45) \\
    \midrule
    Ensemble & \textbf{0.65}(\textbf{0.61}) & \textbf{0.30}(\textbf{0.51}) & \textbf{0.30}(\textbf{0.42}) & \textbf{0.42}(\textbf{0.51}) \\
    \bottomrule
  \end{tabular*}
  \caption{Warm-started ontology assignment using individual retrieval encoders and calibrated cross-encoder aggregation under the Pivot-Quilt recipe. Results are formatted as \textit{WF1(BAcc)}; \textbf{bold} denotes the highest reported value.}
  \label{tab:supp_warmstart}
\end{table}

Table~\ref{tab:supp_warmstart} shows that no single pretrained encoder records the highest values across all tasks.
PathGen, CONCH, and MUSK each provide useful but incomplete ontology assignments, reflecting the heterogeneity of their training data and representation spaces.
Calibrated cross-encoder aggregation records the highest average point estimates, exceeding the cold-started values while avoiding the additional bootstrap training stage.
On this development suite, ontology-wise quantile-score aggregation records higher average point estimates than cold-start retrieval or any single warm-start encoder.

\section{Detailed ablation results}
\label{sec:supp_abl}
Figure~\ref{fig:ablation-summary} in the main paper plots three-task averages for compactness.
Tables~\ref{tab:supp_loss_weights}--\ref{tab:supp_retrieval_count} report the complete task-level values used to construct that figure.

\begin{table}[!htb]
  \centering
  \setlength{\tabcolsep}{1.8pt}
  \small
  \renewcommand{\arraystretch}{1.18}
  \begin{tabular*}{\linewidth}{@{\extracolsep{\fill}}cccccc@{}}
    \toprule
    $w_1$ & $w_2$ & CRC-100K & SICAP & WSSS4 & \textbf{Average} \\
    \midrule
    1 & 1 & \textbf{0.65}(\textbf{0.61}) & \textbf{0.30}(\textbf{0.51}) & 0.30(0.42) & \textbf{0.42}(\textbf{0.51}) \\
    \midrule
    0.5 & 1 & 0.58(0.57) & 0.27(0.40) & 0.39(0.53) & 0.41(0.50) \\
    0 & 1 & 0.43(0.39) & 0.25(0.31) & 0.37(0.41) & 0.35(0.37) \\
    1 & 0.5 & 0.48(0.49) & 0.20(0.32) & \textbf{0.43}(\textbf{0.55}) & 0.37(0.46) \\
    1 & 0 & 0.43(0.44) & 0.22(0.36) & 0.31(0.39) & 0.32(0.40) \\
    \midrule
    \multicolumn{2}{c}{w/ TOC} & 0.49(0.40) & \textbf{0.46}(0.33) & 0.41(0.40) & 0.38(0.42) \\
    \bottomrule
  \end{tabular*}
  \caption{Complete Pivot-Quilt loss-component ablation. Results are formatted as \textit{WF1(BAcc)}; bold denotes the highest reported value.}
  \label{tab:supp_loss_weights}
\end{table}

\begin{table}[!htb]
  \centering
  \setlength{\tabcolsep}{1.5pt}
  \small
  \renewcommand{\arraystretch}{1.18}
  \begin{tabular*}{\linewidth}{@{\extracolsep{\fill}}lcccc@{}}
    \toprule
    Source & CRC-100K & SICAP & WSSS4 & \textbf{Average} \\
    \midrule
    PathGen & 0.55(0.52) & 0.26(0.39) & 0.27(0.35) & 0.36(0.42) \\
    CONCH   & 0.58(0.54) & 0.25(0.43) & 0.28(0.31) & 0.37(0.43) \\
    MUSK    & 0.62(0.58) & 0.29(0.48) & 0.26(0.30) & 0.39(0.45) \\
    \midrule
    Aggregation & \textbf{0.65}(\textbf{0.61}) & \textbf{0.30}(\textbf{0.51}) & \textbf{0.30}(\textbf{0.42}) & \textbf{0.42}(\textbf{0.51}) \\
    \bottomrule
  \end{tabular*}
  \caption{Complete Pivot-Quilt comparison of individual ontology retrieval encoders and calibrated cross-encoder aggregation. Results are formatted as \textit{WF1(BAcc)}; bold denotes the highest reported value.}
  \label{tab:supp_retrieval_sources}
\end{table}

\begin{table}[!htb]
  \centering
  \setlength{\tabcolsep}{2pt}
  \small
  \renewcommand{\arraystretch}{1.18}
  \begin{tabular*}{\linewidth}{@{\extracolsep{\fill}}ccccc@{}}
    \toprule
    $K$ & CRC-100K & SICAP & WSSS4 & \textbf{Average} \\
    \midrule
    1 & 0.35(0.38) & 0.18(0.27) & 0.22(0.28) & 0.25(0.31) \\
    3 & \textbf{0.65}(\textbf{0.61}) & \textbf{0.30}(\textbf{0.51}) & \textbf{0.30}(\textbf{0.42}) & \textbf{0.42}(\textbf{0.51}) \\
    5 & 0.50(0.48) & 0.27(0.33) & \textbf{0.30}(0.32) & 0.36(0.37) \\
    7 & 0.45(0.44) & 0.23(0.29) & 0.28(0.30) & 0.32(0.34) \\
    \bottomrule
  \end{tabular*}
  \caption{Complete Pivot-Quilt ablation over the ontology retrieval count $K$. Results are formatted as \textit{WF1(BAcc)}; bold denotes the highest reported value.}
  \label{tab:supp_retrieval_count}
\end{table}

\subsection{Mechanism controls}
Table~\ref{tab:supp_mechanism_controls} reports three controls under the same seed-0 Pivot-Quilt training and evaluation protocol.
The random-ontology control replaces the retrieved ontology assignments with random entries while preserving the number of auxiliary ontology narrations.
The no-caption control retains the retrieved ontology narrations but removes the original captions, whereas the 50\% caption-shuffle control randomly reassigns captions for half of the training pairs while leaving their retrieved ontology assignments unchanged.
All three interventions substantially reduce downstream performance, supporting that Pivot relies on both image-conditioned ontology supervision and intact image--caption correspondence.
The no-caption control remains relatively strong because its retrieved ontology narrations are still conditioned on each image and provide semantically focused positive targets; its lower average than Full Pivot indicates that the original captions supply complementary supervision.

\begin{table}[!htb]
  \centering
  \setlength{\tabcolsep}{1.5pt}
  \small
  \begin{tabular*}{\linewidth}{@{\extracolsep{\fill}}lcccc@{}}
    \toprule
    Control & CRC-100K & SICAP & WSSS4 & \textbf{Average} \\
    \midrule
    Full Pivot & 0.65(0.61) & 0.30(0.51) & 0.30(0.42) & 0.42(0.51) \\
    Random IDs & 0.11(0.11) & 0.19(0.18) & 0.26(0.26) & 0.19(0.18) \\
    No caption & 0.61(0.57) & 0.21(0.39) & 0.36(0.40) & 0.39(0.46) \\
    50\% shuffle & 0.25(0.27) & 0.15(0.30) & 0.36(0.37) & 0.25(0.31) \\
    \bottomrule
  \end{tabular*}
  \caption{Pivot-Quilt mechanism controls on the three development tasks. Results are formatted as \textit{WF1(BAcc)}. Each control changes only the stated ontology or caption condition while retaining the remaining training and evaluation settings.}
  \label{tab:supp_mechanism_controls}
\end{table}

\section{Human evaluation of ontology retrieval}
\label{sec:supp_human}
To directly evaluate retrieval quality, we randomly sampled 300 Quilt-1M training images after Pivot-Quilt ontology retrieval and asked two physicians to independently review up to the top five retrieved narration texts for each image.
Reviewers rated whether each image-narration pair was fully relevant, partially relevant, or irrelevant.
We use a strict dual-review agreement criterion: a pair is counted as fully relevant only when both reviewers assign that rating.
Under this criterion, 279 of 300 top-1 pairs (93.0\%), 657 of 900 cumulative top-3 pairs (73.0\%), and 984 of 1,500 cumulative top-5 pairs (65.6\%) were fully relevant.
Both reviewers judged the association insufficient for 11 top-1, 104 cumulative top-3, and 376 cumulative top-5 pairs.
For every pair outside the strict fully-relevant set, at least one reviewer rated the narration as partially relevant or irrelevant.
The complementary proportion is therefore not a false-assignment rate: it also includes partially relevant pairs and reviewer disagreements under the strict criterion.
The decline at larger cutoffs agrees with the $K$ ablation in Figure~\ref{fig:ablation-summary}(c) of the main paper and motivates using a small retrieval set.

\subsection{Detailed physician-review analysis}
All 1,500 image--narration pairs received separate three-category ratings from both physicians.
Across the complete top-5 audit, the physicians assigned fully relevant labels to 1,059 (70.6\%) and 1,049 (69.9\%) pairs, partially relevant labels to 226 (15.1\%) and 228 (15.2\%) pairs, and irrelevant labels to 215 (14.3\%) and 223 (14.9\%) pairs, respectively.
Their exact agreement was 1,290/1,500 (86.0\%), and quadratically weighted Cohen's $\kappa$ was 0.770.
Table~\ref{tab:supp_physician_confusion} gives the complete confusion matrix.
Of the 210 nonmatching ratings, 156 (74.3\%) differed by one ordinal category; in the remaining 54 (25.7\%), one physician assigned fully relevant and the other assigned irrelevant.

\begin{table}[!htb]
  \centering
  \setlength{\tabcolsep}{2.7pt}
  \small
  \begin{tabular*}{\linewidth}{@{\extracolsep{\fill}}lrrrr@{}}
    \toprule
    & \multicolumn{3}{c}{Physician 2} & \\
    \cmidrule(lr){2-4}
    Physician 1 & Fully & Partially & Irrelevant & Total \\
    \midrule
    Fully       & 984 & 46  & 29  & 1,059 \\
    Partially   & 40  & 149 & 37  & 226 \\
    Irrelevant  & 25  & 33  & 157 & 215 \\
    \midrule
    Total       & 1,049 & 228 & 223 & 1,500 \\
    \bottomrule
  \end{tabular*}
  \caption{Three-category physician-rating confusion matrix over all reviewed image--narration pairs.}
  \label{tab:supp_physician_confusion}
\end{table}

Table~\ref{tab:supp_physician_rank} separates the audit by retrieval rank rather than pooling deeper results into cumulative top-$k$ values.
Rank 1 has the highest strict dual-review relevance rate at 93.0\%; each deeper rank is below 65\%, despite minor non-monotonic variation within the finite sample.
The high exact agreement and weighted $\kappa$ at ranks 4 and 5 should not be interpreted as high retrieval relevance: at these ranks, both physicians instead agreed on a partially relevant or irrelevant label for 126 and 94 pairs, respectively.
Together with the cumulative rates above, this rank-wise pattern supports using a small retrieval set rather than treating all deeper candidates as equally reliable positives.

\begin{table}[!htb]
  \centering
  \setlength{\tabcolsep}{3pt}
  \small
  \begin{tabular*}{\linewidth}{@{\extracolsep{\fill}}crrr@{}}
    \toprule
    Rank & Strict full & Exact agreement & QWK \\
    \midrule
    1 & 279/300 (93.0\%) & 288/300 (96.0\%) & 0.626 \\
    2 & 184/300 (61.3\%) & 227/300 (75.7\%) & 0.440 \\
    3 & 194/300 (64.7\%) & 228/300 (76.0\%) & 0.390 \\
    4 & 155/300 (51.7\%) & 281/300 (93.7\%) & 0.957 \\
    5 & 172/300 (57.3\%) & 266/300 (88.7\%) & 0.919 \\
    \bottomrule
  \end{tabular*}
  \caption{Rank-wise strict dual-review relevance, exact agreement, and quadratically weighted Cohen's $\kappa$ (QWK).}
  \label{tab:supp_physician_rank}
\end{table}

\begin{table*}[!t]
  \centering
  \small
  \setlength{\tabcolsep}{1.2pt}
  \begin{tabular*}{\textwidth}{@{\extracolsep{\fill}}l*{11}{c}@{}}
    \toprule
    Task & Quilt & KEP & PathGen & PathGen-L & MUSK & Concept & Pheno & KEEP & Pivot-L & Pivot-H & \color{gray}CPath \\
    \midrule
    C100K & 72.9{$\pm$0.5} & 63.6{$\pm$2.1} & 75.6{$\pm$0.8} & 92.9{$\pm$1.0} & 32.8{$\pm$1.6} & 40.2{$\pm$2.2} & 25.5{$\pm$1.1} & 64.9{$\pm$3.3} & \underline{93.7{$\pm$0.6}} & \textbf{95.3{$\pm$0.2}} & \color{gray}99.4{$\pm$0.2} \\
    SICAP & 33.5{$\pm$3.0} & 34.4{$\pm$5.5} & 39.9{$\pm$3.5} & 42.3{$\pm$3.8} & 25.0{$\pm$0.0} & 30.3{$\pm$2.9} & 25.0{$\pm$0.0} & 35.9{$\pm$2.9} & \underline{49.3{$\pm$1.5}} & \textbf{52.0{$\pm$2.6}} & \color{gray}70.3{$\pm$5.4} \\
    WSSS4 & 81.9{$\pm$5.2} & 72.2{$\pm$2.3} & 86.2{$\pm$2.2} & 93.1{$\pm$0.3} & 43.0{$\pm$2.6} & 53.3{$\pm$1.9} & 34.5{$\pm$1.4} & 69.6{$\pm$1.6} & \textbf{94.8{$\pm$0.5}} & \underline{93.2{$\pm$0.4}} & \color{gray}96.2{$\pm$0.3} \\
    BACH & 28.1{$\pm$5.9} & 28.4{$\pm$6.4} & 28.5{$\pm$4.8} & 43.2{$\pm$6.1} & 26.1{$\pm$1.8} & 33.3{$\pm$7.3} & 26.6{$\pm$1.5} & 39.0{$\pm$6.5} & \underline{51.8{$\pm$6.3}} & \textbf{67.0{$\pm$5.0}} & \color{gray}75.0{$\pm$6.9} \\
    MSI & 68.1{$\pm$0.2} & 67.0{$\pm$0.3} & 71.8{$\pm$0.5} & \textbf{75.9{$\pm$0.2}} & 68.0{$\pm$0.3} & 67.7{$\pm$0.5} & 62.1{$\pm$2.0} & 72.4{$\pm$0.3} & \underline{75.2{$\pm$0.6}} & 73.3{$\pm$0.4} & \color{gray}85.4{$\pm$0.4} \\
    LC25 & 96.0{$\pm$0.1} & 95.2{$\pm$0.1} & 96.8{$\pm$0.1} & \underline{98.5{$\pm$0.0}} & 97.5{$\pm$0.2} & 95.2{$\pm$0.1} & 89.8{$\pm$0.7} & 97.6{$\pm$0.1} & 97.3{$\pm$0.1} & \textbf{99.2{$\pm$0.0}} & \color{gray}99.9{$\pm$0.0} \\
    PNuke & 81.9{$\pm$1.1} & 83.0{$\pm$0.5} & 84.0{$\pm$0.7} & 88.3{$\pm$0.4} & 63.9{$\pm$1.0} & 63.7{$\pm$1.5} & 50.0{$\pm$0.0} & \underline{91.3{$\pm$0.8}} & 88.4{$\pm$0.6} & \textbf{95.0{$\pm$0.2}} & \color{gray}95.8{$\pm$0.3} \\
    RenalC & 65.5{$\pm$0.4} & 57.6{$\pm$0.4} & 71.1{$\pm$0.7} & \textbf{81.2{$\pm$0.4}} & 52.6{$\pm$0.5} & 46.0{$\pm$0.3} & 26.7{$\pm$0.3} & 62.7{$\pm$0.3} & \underline{79.5{$\pm$0.6}} & 77.0{$\pm$0.9} & \color{gray}89.2{$\pm$0.7} \\
    SkinCa & 83.1{$\pm$0.5} & 69.1{$\pm$0.1} & 87.3{$\pm$0.4} & \textbf{93.4{$\pm$0.2}} & 64.7{$\pm$0.3} & 60.7{$\pm$0.2} & 43.1{$\pm$0.3} & 82.9{$\pm$0.2} & \underline{91.2{$\pm$0.4}} & \underline{91.2{$\pm$0.5}} & \color{gray}98.5{$\pm$0.1} \\
    Pcam & 87.4{$\pm$0.2} & 85.1{$\pm$0.2} & 89.6{$\pm$0.2} & \underline{91.8{$\pm$0.3}} & 89.5{$\pm$0.3} & 86.8{$\pm$0.1} & 82.2{$\pm$0.4} & 90.5{$\pm$0.2} & 90.4{$\pm$0.2} & \textbf{94.2{$\pm$0.2}} & \color{gray}96.5{$\pm$0.1} \\
    UT & 57.6{$\pm$0.2} & 50.1{$\pm$0.1} & 66.0{$\pm$0.2} & \underline{74.0{$\pm$0.3}} & 57.1{$\pm$0.1} & 48.9{$\pm$0.1} & 35.1{$\pm$0.1} & 71.3{$\pm$0.1} & 70.6{$\pm$0.3} & \textbf{76.6{$\pm$0.2}} & \color{gray}90.1{$\pm$0.7} \\
    BRACS & 19.3{$\pm$0.3} & 21.1{$\pm$1.5} & 19.2{$\pm$1.7} & 23.2{$\pm$3.8} & 16.1{$\pm$2.1} & 16.6{$\pm$2.1} & 13.4{$\pm$1.9} & 19.8{$\pm$4.8} & \underline{31.8{$\pm$2.2}} & \textbf{35.7{$\pm$2.6}} & \color{gray}48.0{$\pm$5.2} \\
    \midrule
    \textbf{Average} & 64.6{$\pm$1.5} & 60.6{$\pm$1.6} & 68.0{$\pm$1.3} & 74.9{$\pm$1.4} & 53.0{$\pm$0.9} & 53.6{$\pm$1.6} & 42.8{$\pm$0.8} & 66.5{$\pm$1.7} & \underline{76.2{$\pm$1.2}} & \textbf{79.1{$\pm$1.1}} & \color{gray}87.0{$\pm$1.7} \\
    \bottomrule
  \end{tabular*}
  \caption{Linear-probe balanced accuracy on 12 downstream classification tasks (mean $\pm$ standard deviation, in percent). Bold and underlining denote the highest and second-highest reported values among the non-gray models. CPath denotes CPathCLIP, shown in gray as a larger reference model. Quilt, Concept, and Pheno denote Quilt-Net, ConceptCLIP, and PhenoLIP.}
  \label{tab:linear_probe}
\end{table*}

\begin{figure*}[!t]
  \centering
  \includegraphics[width=0.625\textwidth,trim=151bp 12bp 177bp 14bp,clip]{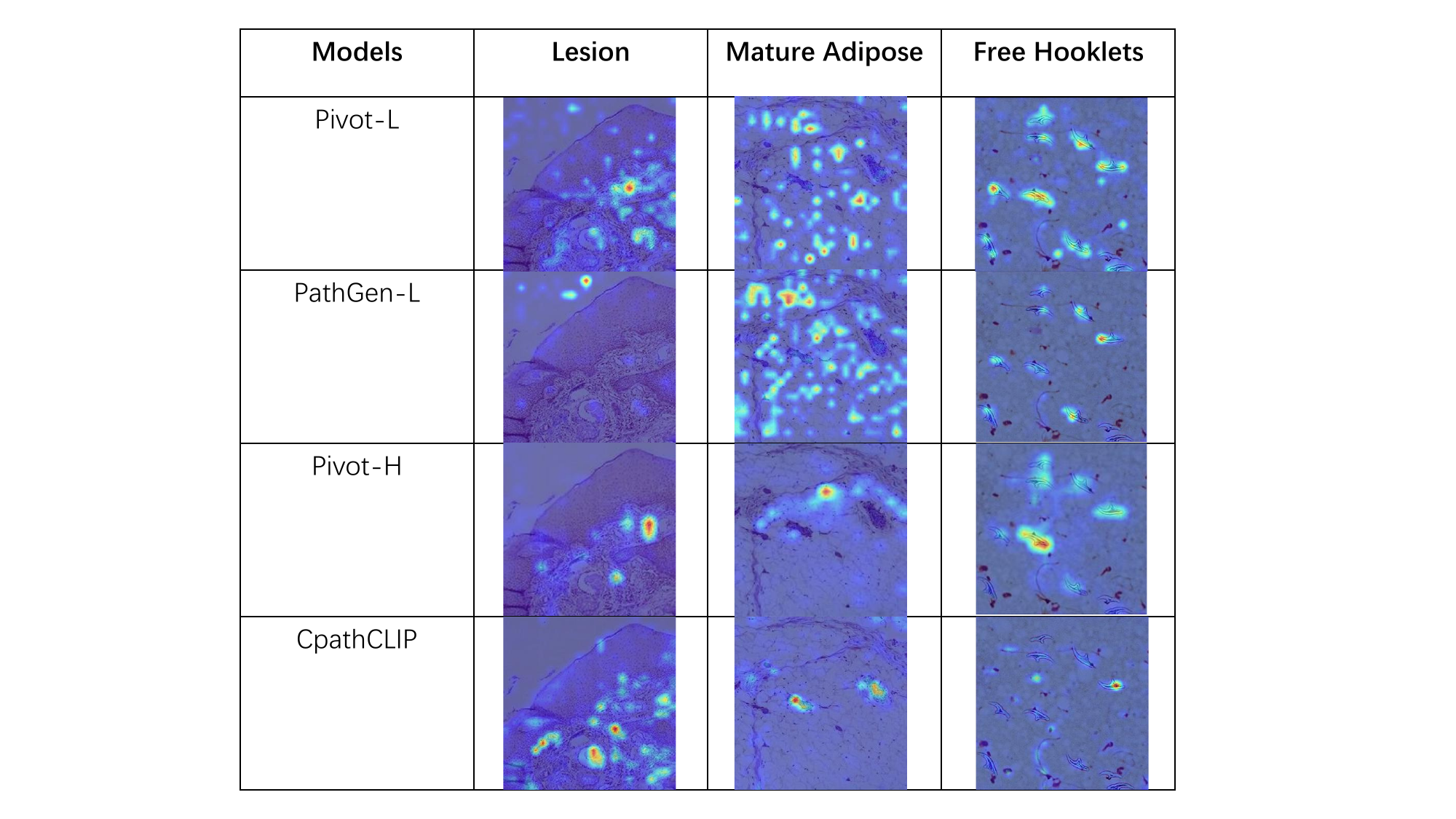}
  \caption{Comparison of the attention maps generated by Pivot-L and PathGen-L, and by Pivot-H and CPathCLIP.}
  \label{fig:gradcam}
\end{figure*}

\section{Linear probe results}
\label{sec:linear_probe}

To evaluate visual representation quality, we randomly split each of the 12 datasets into training and test sets at a fixed 8:2 ratio.
We appended a single linear layer to each frozen visual encoder and trained it for one epoch with a learning rate of 0.001 and batch size 256.
Each experiment was repeated 10 times, and we report the mean balanced accuracy and standard deviation.

Using the same protocol, we additionally evaluate PhenoLIP~\citep{liang_phenolip_2026} and KEEP~\citep{zhou_keep_2026}.
Across the non-gray models in Table~\ref{tab:linear_probe}, Pivot-H and Pivot-L rank first and second in average balanced accuracy; after including the larger CPathCLIP reference model~\citep{sun2025cpath}, they rank second and third overall.
Both Pivot variants therefore record higher average linear-probe point estimates than all listed comparable-scale pathology VL baselines, although this heterogeneous model comparison does not isolate the contribution of Pivot from architecture and pretraining-data differences.

\section{Attention maps visualization}
\label{sec:supp_maps}

Figure~\ref{fig:gradcam} qualitatively compares the spatial responses of Pivot and representative pathology VL baselines for lesion, mature adipose, and free-hooklet concepts.
Across these examples, Pivot produces attention maps of comparable localization quality and, in several cases, highlights structures associated with the queried concept more completely or prominently.
A plausible explanation is that an image's original caption often names only a subset of the pathology entities and morphological findings visible in the tissue.
Pivot supplements this incomplete supervision with image-wise retrieved ontology narrations, allowing IOC and VOC to expose the visual encoder to relevant concepts that may be absent from the original caption.
This additional concept supervision can improve concept--region alignment while retaining the original image--caption signal; the visualization is qualitative and is not used as a segmentation evaluation.

\end{document}